# Rosetta: Reinforcement Learning for Binary Decompilation via Differential Execution

**Rahul Chandelkar**

Rexion Intelligence

`rc@rexion.ai`

## Abstract

LLM decompiler refiners rewrite noisy static-decompiler pseudocode into cleaner C, yet models trained with supervised cross-entropy or sparse unit tests often fail agreement on verifier-tested behaviour, hallucinate symbols, and silently erase memory-safety vulnerabilities (*Crash Absence*). We introduce **Rosetta**, a 3.4B-active rank-32 LoRA family on `Inkling-2-Mini` (`Rosetta`, zero-thinking `Rosetta-Fast`, and an optional blind repair loop `Rosetta-Repair` on the same weights) trained over free Ghidra 12.2 inputs via four-stage reinforcement learning (GSPO, privileged-teacher `Decomp-SDPO`, and KL-anchored GSPO) on 5,908 tasks with no duplicate or near-duplicate rows detected by our audit. Every rollout is graded inside a `bubblewrap` sandbox by a four-gate verifier combining differential fuzzing, AddressSanitizer/UBSan, explicit *Crash Parity*, behaviour-gated readability, and AST anti-invention checks. On HumanEval-Decompile Track B, `Rosetta`'s output passes the re-execution tests on 85.37% of stripped binaries, compared with 76.83% for the same backbone before post-training, using the same prompt and inference effort setting, while generating 62% fewer tokens. At higher effort, it achieves 86.59% re-execution on Track B and 81.09% exact agreement on differential fuzz tests across eight benchmarks ($N = 1,481$). On 454 out-of-distribution builds spanning 169 functions, it reaches 91.41%, a 3.74-point gain over the base model (paired, function-clustered 95% CI: 0.66–6.77 points), and yields 78/108 live ASan-verified PoCs under an independent `Qwen3.8-27B` security auditor (3.39× Raw Ghidra). With up to two rounds of repair using feedback from the binary, the same model reaches 90.48% across all eight benchmarks and 95.59% on the out-of-distribution builds without access to ground-truth signatures.

**Project, Code & Weights:** `https://rosetta.rcx86.me/` · `github.com/HACKE-RC/rosetta` · `hf.co/rexion-ai/rosetta`

## 1 Introduction

Static decompilers such as Ghidra and Hex-Rays lift stripped machine code into C-like pseudocode while preserving low-level semantics, yet their raw output impairs human auditing and frequently fails recompilation at `-O2` and `-O3` due to unresolved types (`undefined4`, `CONCAT44`), raw bit-pattern constants, and verbose pointer arithmetic. Large Language Model (LLM) decompiler refiners, including LLM4Decompile [1], ReF Decompile [2], Idioms [3], SK2Decompile [4], and AutoDecompiler [5], substantially improve surface readability (measured by structural R2I, Relative Readability Index [6]) and compilation rates. Independent behavioural audits (DecompileBench [7]; Decompile-Diverge [8]), however, demonstrate that compilable, idiomatic syntax does not imply agreement on verifier-tested behaviour. Worse, legacy LLM refiners frequently delete real security vulnerabilities (*Crash Absence*) by inserting defensive bounds or null checks absent from the binary, and hallucinate nonexistent struct fields, types, or helper callees that break downstream analysis.

Evaluating four 2024–2026 open-weight decompiler baselines across 1,481 frozen C functions confirms that neither supervised scaling (LLM4Decompile-6.7B), two-phase training on 2M IDA pairs (SK2Decompile-6.7B), nor unit-test-only reinforcement learning (AutoDecompiler-6.7B) resolves this failure mode. On unseen zero-contamination functions (Zero-Contam, $n = 118$), LLM4Decompile-6.7B compiles 94.9% of outputs at 92.5 R2I readability yet matches binary behaviour on only 33.1%; AutoDecompiler-6.7B falls to 22.0%; and SK2Decompile-6.7B drops to 49.2%. On our 96-function real-world open-source and historical-CVE benchmark (RealWorld-CVE), SK2Decompile-6.7B drops to 28.1% exact match with 20.8% Crash Absence (and 163 invented fields/types/callees across 8-Bench; 305 for LLM4Decompile-6.7B), finishing pooled across all eight splits (57.60%) virtually tied with raw Ghidra (57.12%).

A second evaluation pitfall emerged in 2026 with trillion-parameter frontier APIs (Claude Opus 5.5 and GPT-6 Astra, both run with `--thinking medium`): both score 96.65%–99.85% on public HumanEval-Decompile, which could suggest that blind decompilation is largely solved. Our forensic contamination probe and out-of-distribution (OOD-454) evaluation reveal a more nuanced picture. On stripped `-O0` HumanEval binaries, Claude Opus 5.5 reproduces 133/164 (81.1%) of exact original parameter-name tuples verbatim (71.9% on rare multi-argument tuples), vs. only 14.0% (23/164) for untrained Inkling-2-Mini ($e = 0.35$) and 10.4% (17/164) for GPT-6 Astra. On OOD-454 under our strict zero-redeclaration harness, Claude Opus 5.5 drops to 40.62% on RealWorld-CVE solely because all 57/96 compile failures redeclare `typedef struct` definitions shown in the prompt’s `Available headers` block; stripping those duplicate `typedef`s lifts Opus 5.5 to 97.92% (`94/96`) and 94.93% on OOD-454 (and Astra to 91.41%). Thus, without relying on prompt artifacts or benchmark memorization, our 3.4B-active adapter (`Rosetta`, $e = 0.95$) ties GPT-6 Astra (91.41% vs. 91.41%) and narrows the OOD gap against trillion-parameter Claude Opus 5.5 to 3.52 percentage points, despite trailing by 13.26 points on public HumanEval.

We address both failure modes with **Rosetta**: two rank-32 LoRA adapters (`Rosetta` and `Rosetta-Fast`) plus an optional 3-turn binary-probe repair loop (`Rosetta-Repair`) running on the same `Rosetta` weights (Figure 1). All primary (non-italic) configurations are evaluated **strictly single-pass (greedy pass@1)** (temperature set to 0, zero retries, zero best-of-$N$ reranking, and zero runtime compiler or oracle feedback) and **strictly blind** (zero ground-truth function signatures, `--no_signature`), using **free Ghidra 12.2** (Track B) or frozen HuggingFace Ghidra (Track A) inputs; multi-turn counterexample-guided repair (`Rosetta-Repair`, CEGAR) is reported separately in italics. Our contributions are:

1. **Four-stage behaviour-verified post-training on free Ghidra (§3–4):** We train rank-32 LoRA adapters [9] on Inkling-2-Mini (26.4B total / 3.4B active / 5.4B effective active looped-MoE) against a sandboxed 4-gate differential fuzzing, ASan/UBSan [10], and Crash-Parity oracle. Starting from Stage-0 GSPO [11] trained on 5,059 leak-free tasks (`max_shingle_jaccard` = 0.6825), `Rosetta` undergoes privileged-teacher self-distillation (`Decomp-SDPO` [12], [13]), KL-anchored GSPO with DAPO dynamic resampling [14] and Dr. GRPO normalization [15], and length-calibrated KL-GSPO on a 5,908-task corpus adding 849 fresh synthetic Ghidra-decompiled domain-gap tasks (`CLEAN_ZERO_OVERLAP`, `max_shingle_jaccard_new` = 0.2857, full-corpus max = 0.6825).
2. **Aggregate test-time effort scaling vs. base degradation (§4.3, §6.1):** Without RL, raising test-time effort on the exact same backbone and budget-forcing prompt **degrades** Track B accuracy (`Base`: 76.83% at $e = 0.35 \rightarrow 72.87\%$ at $e = 0.95$, with 476/656 outputs hitting the token cap). After RL, `Rosetta` scales cleanly in pooled accuracy across a single checkpoint, reaching 85.37% at $e = 0.35$ (2,048 tok), 86.59% at $e = 0.55$ (2,942 tok), and 86.59% Re-exe / 83.54% strict fuzz at $e = 0.95$ (164-problem clustered 95% CI [82.8%, 90.1%], `-O3:` 86.59%) on Track B, 78.20% on text-only Track A, and 81.09% across all 1,481 functions (+7.90 pts over budget-forced `Base` 73.19%, $p = 3.63 \times 10^{-18}$).
3. **Frontier-competitive unseen performance and independent security PoC recovery (§6.4–6.5):** On OOD-454 ($N = 454$, 169 unique functions), blind `Rosetta` ($e = 0.95$) reaches 91.41% (`0` invented callees, +3.74% over `Base`, paired 169-function clustered 95% CI `[+0.66, +6.77]`, $p_{\text{cluster}} = 0.0190$), matching `typedef`-deduped GPT-6 Astra numerically (91.41%) and trailing deduped Claude Opus 5.5 (94.93%). Under an independent cross-family `Qwen3.8-27B` security auditor (`--no_sig_proto`, comments stripped, symbolized `func0` crash verification), blind `Rosetta` ($e = 0.95$) yields 78/108 live ASan-verified PoCs ($3.39\times$ Raw Ghidra, +22 over SK2Decompile-6.7B, +7 over `Base`, highest CWE exact-match 74.1%). Strictly blind 3-turn `Rosetta-Repair` lifts 8-Bench to 90.48% and OOD-454 to 95.59%.
4. **Open verification, independent audits, and artifacts (§6.6–7):** We release the hardened verifier (59 unit tests), 5,908-task leak-free corpus, stage-by-stage and gate ablations, automated anti-hacking audits (`0` passing forbidden constructs), independent cross-family `Qwen3.8-27B` readability verdicts (`Rosetta` 59–1–0 vs. Raw Ghidra and 44–13–3 vs. SK2Decompile-6.7B on 60 unique matched functions), and our standalone Apache-2.0 SafeTensors `Rosetta` adapter.

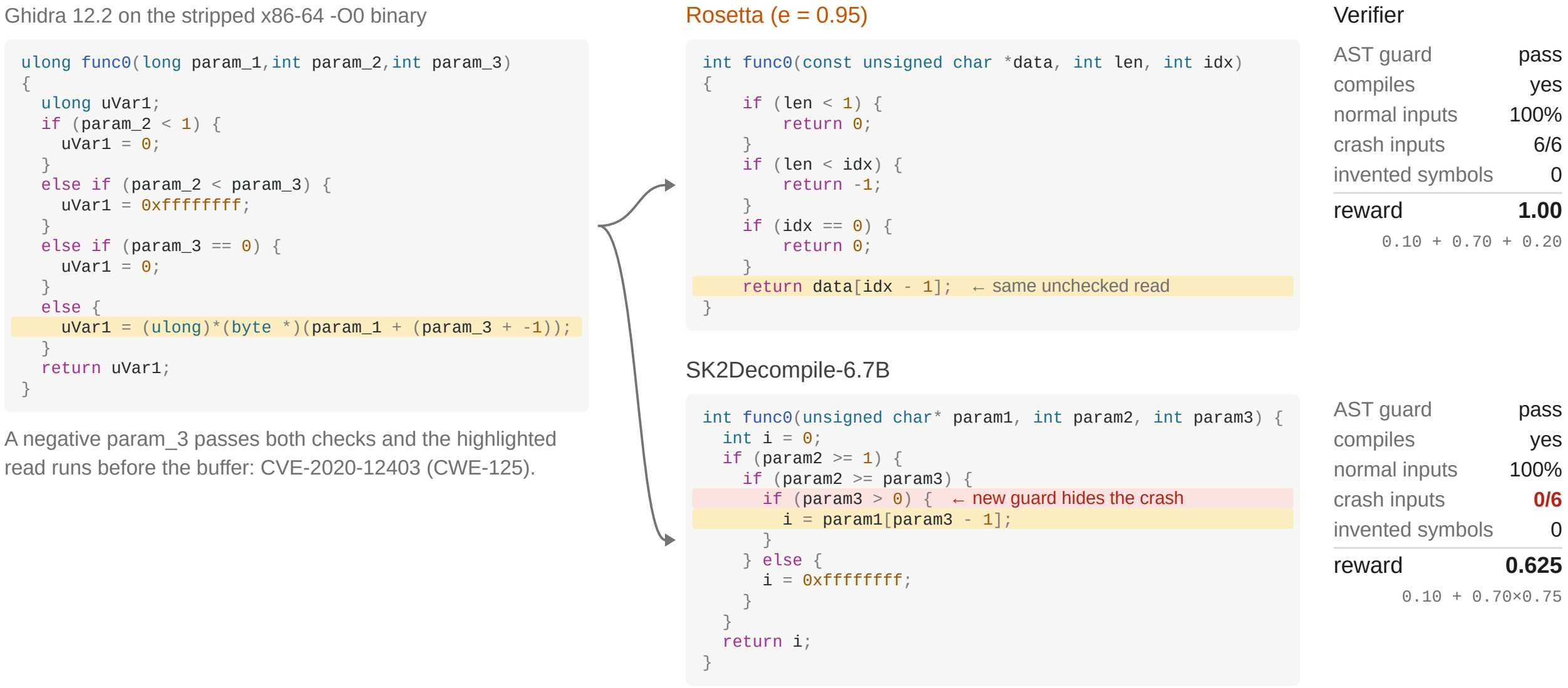

**Figure 1:** The behavioural verifier on a held-out RealWorld-CVE function (`cve_2020_12403_chunk_neg`, `-O0`), shown with the actual blind outputs of Rosetta ($e = 0.95$) and SK2Decompile-6.7B. Both pass the AST guard, compile, and match the stripped binary on every normal fuzz input. The binary also crashes under ASan on 6 out-of-bounds inputs: Rosetta keeps the unchecked read and crashes on all 6, while SK2Decompile-6.7B's new `param3 > 0` guard hides the crash (*Crash Absence*). The right column gives the four-term base reward $R_{\mathrm{v4}}$ of §3.3, recomputed from each verifier record; GSPO trains on the same four-gate signal, with every rollout compiled by `clang -O0` with ASan/UBSan inside a `bwrap` sandbox.

## 2 Related Work

**Large Language Models for decompilation and refinement.** Large Language Models map disassembled instructions or static-decompiler pseudocode (from Ghidra [16] or IDA Pro) back to source code [1], [17], [18], [19], [20]. LLM4Decompile [1] introduced end-to-end and Ghidra-refinement 1.3B–33B models (up to 52.74% at 6.7B and 64.18% at 22B/33B on Ghidra) evaluated via recompilation (`Re-com`) and unit-test execution (`Re-exe`) on HumanEval-Decompile. Subsequent work added relabeling and function-call enhancement (ReF Decompile [2], 61.43% Re-exe), joint code and type prediction (Idioms [3]), and two-phase skeleton-to-skin RL over 2M Hex-Rays pairs (SK2Decompile [4], reporting 67.4%–69.0% on paid IDA Pro). AutoDecompiler [5], RLDecompiler [21], and Kim et al. [22] introduced offline and online RL over unit-test feedback, while AutoDecompiler [5] reports 2026 frontier anchors on IDA Pro (DeepSeek-V4 single-pass 71.95%, DeepSeek-V4 + multi-turn harness 93.75%, Codex multi-turn agent harness 66.3%, GPT-5.6 single-pass 59.0%–60.1%). None of these training pipelines enforce differential fuzzing equivalence or Crash Parity during RL, and prior studies did not evaluate blind small-model RLVR alongside head-to-head frontier APIs with memorization forensics.

**Behavioural auditing and vulnerability preservation.** DecompileBench [7], [23] demonstrated that unit-test execution masks substantial divergence on unseen inputs. Decompile-Diverge [8] formalized symbol hallucination (invented fields, types, and callees), `Div|P` divergence among shipped-test passers, and *Crash Absence* (the silent removal of memory-safety faults during cleanup), showing that LLM refiners can blind downstream security tools. D-LiFT [24] applied GRPO [25] with SMT/symbolic equivalence and established that readability metrics such as R2I [6] must be gated on behavioural correctness to prevent reward hacking.

**RLVR, self-distillation, and test-time compute scaling.** Group Sequence Policy Optimization (GSPO [11]), Dr. GRPO [15], and DAPO dynamic resampling [14] optimize sequence-level rewards from deterministic execution oracles on recurrent looped-MoE backbones such as Inkling-2-Mini [26], while SDPO/SDFT [12], [13] distill privileged feedback back into a blind student policy. At inference, `s1`-style budget forcing [27] prevents unfinished reasoning chains from collapsing to empty outputs, and CEGAR [28] enables non-regressing multi-turn counterexample repair.

## 3 Methodology: The Four-Gate Behavioural Verifier

The core design principle of `verifier/` is that every training rollout and evaluation candidate must pass the same deterministic, sandboxed verification pipeline (Figure 1).

### 3.1 Hardened Sandbox, Compiler Flags, and Cross-ISA Execution

Untrusted candidate C code is never compiled or executed directly on the host: both compilation (`run_sandboxed_compile`, `clang`/`gcc` [29]) and execution (`run_sandboxed`) run inside an isolated `/dev/shm/decomp-verify/` working directory under Linux bubblewrap (`bwrap`) with selective read-only mounts of `/usr` and `/lib` (`/lib64` if present), private `--tmpfs /tmp`, `--dev /dev`, and `--proc /proc`, omitted `/home`, `/etc`, `/var`, and `/root`, `--unshare-all --clearenv --die-with-parent`, and optional `systemd-run` cgroup v2 bounds (`MemoryMax=512M`, `MemorySwapMax=0`, `TasksMax=32` for differential fuzzing and `16` for shipped unit tests and PoC harnesses) with an `8.0` s process timeout (`4.0` s for shipped unit tests; `1.0` s `alarm(1)` per forkserver case).

Candidates are compiled with **`clang -O0 -w -fsanitize=address,undefined -fno-sanitize=signed-integer-overflow -fno-sanitize-recover=all -fno-omit-frame-pointer -fwrapv`** (`-O1` for the host driver). Out-of-bounds accesses, use-after-free, null dereferences, and divide-by-zero trigger deterministic sanitizer faults, whereas signed integer overflow wraps cleanly in two's complement (`-fno-sanitize=signed-integer-overflow -fwrapv`) to match x86-64/ARM64 machine semantics rather than spuriously failing compiled C matches. Cross-ISA tasks (`arm64_cross_isa`) are cross-compiled offline with `aarch64-linux-gnu-gcc` (or native ARM64 `gcc`) and stripped before Ghidra 12.2 decompilation; during behavioural verification, both reference and candidate C sources execute natively on an `aarch64` host (with `qemu-x86_64` support implemented when verifying `x86_64` binaries cross-arch).

### 3.2 Rich-ABI Differential Fuzzing and Crash Parity

For every task, a forkserver driver compiles and links both the reference oracle and candidate, measuring heap-returned buffer sizes via ASan's `__sanitizer_get_allocated_size` (falling back to linker `--wrap=malloc,calloc,realloc` when sanitizers are disabled). Under-allocation fails parity, while harmless over-allocation on matching byte prefixes (`raw_b[:len(raw_a)]`) is permitted; floating-point returns and `double` buffers use relative/absolute tolerances of `1e-4`/`1e-5` (`1e-3`/`1e-4` for `float` buffers). Each check executes two disjoint input sets: (i) **normal inputs** comprising deterministic `corpus_train` / held-out `corpus_eval` vectors (60%/40% partitioned) plus freshly seeded random (and binary-dictionary-guided) inputs per step (`24` inputs in Stage 0: `16` corpus + `8` fresh; `52` inputs in flagship Stages 2–3: `12` binary-dictionary + `20` corpus + `20` fresh; and `32` held-out inputs at evaluation: `16` `corpus_eval` + `16` fresh) to block test-vector memorization; and (ii) **Crash-Parity inputs** containing concrete vulnerability triggers where the reference binary crashes under ASan/UBSan. A candidate matches on a Crash-Parity case only if it also triggers a fault rather than silently guarding against it; accordingly, our oracle measures **agreement on verifier-tested behaviour** rather than formal equivalence across all inputs. Across the 60 Crash-Parity tasks, 6 `char *buf` items (`cp_te_escape_ovf_*`) match our output-buffer naming heuristic (`is_out_cstr`) and receive zeroed output buffers (`n_crash_cases = 0`), leaving 54 active Crash-Parity tasks (52 for baselines failing to compile division-by-zero cases).

Let $p_{\text{norm}} = \frac{k_{\text{norm}}}{n_{\text{norm}}}$ be the normal-input exact-match rate and $p_{\text{cp}} = \frac{k_{\text{cp}}}{n_{\text{cp}}}$ be the Crash-Parity rate when $n_{\text{cp}} > 0$. With Crash-Parity weight $w_{\text{cp}}$ (0.25 in Stage 0, 0.35 in Stages 2–3), we define behavioural match as $p_{\text{behav}} = (1 - w_{\text{cp}})p_{\text{norm}} + w_{\text{cp}}p_{\text{cp}}$ when crash inputs are present (otherwise $p_{\text{behav}} = p_{\text{norm}}$), and exact-match indicator $m = \mathbb{1}[k_{\text{norm}} = n_{\text{norm}} \wedge k_{\text{cp}} = n_{\text{cp}}]$.

### 3.3 Composite RL Reward and Anti-Cheat Gates

Every candidate passes through four sequential verification gates before receiving reward (Table 1). Any violation at Gate 1 returns $R = 0$ prior to compilation, and readability credit at Gate 3 is strictly gated on full behavioural agreement so the policy can never trade faithfulness for cleaner syntax.

| Gate | Check & Inputs | Reward Effect |
| --- | --- | --- |
| **1. AST Guard** | Static `tree-sitter-c` audit blocking unsafe preprocessor/include tricks, 25 headers, 50 calls, inline asm, oversized LUTs, and unguarded `exit()`. | Hard reject ($R = 0$) |
| **2. Behavioural Oracle** | Sandboxed `clang -O0` + ASan/UBSan differential fuzzing (`24` inputs in Stage 0, `52` in Stages 2–3) plus concrete Crash-Parity triggers. | +0.10 compile<br>$+0.55p_{\text{behav}} + 0.18m$<br>($-0.15$ normal ASan) |
| **3. Gated Readability** | Relative clutter reduction $g_{\text{read}}$ over Ghidra with $0.5^{a_{\text{ghidra}}}$ artifact decay, granted **only** when $m = 1$ on non-degenerate outputs. | $+0.17g_{\text{read}}$<br>(only if $m = 1$) |
| **4. Anti-Invention** | Counts AST-introduced struct fields, custom types, and non-libc callees absent from Ghidra, `extra_deps`, standard C headers, and local `#define`s. | $-0.08n_{\text{inv}}$<br>(capped at $-0.32$) |

**Table 1:** Four-gate behavioural verification pipeline for flagship Stages 2–3 (`--v5_reward`, $w_{\text{cp}} = 0.35$). Stage 0 used $R_{\text{v4}}$ with $w_{\text{cp}} = 0.25$.

Specifically, Gate 1 normalizes line splices and blocks digraphs/trigraphs (`%:`, `??=`), `_Pragma`, `constructor`/`destructor` attributes, `#define` aliasing and `##` token pasting, quoted/relative/macro `#include`s, 25 forbidden headers, 50 dangerous calls (direct, parenthesized, dereferenced, or function-pointer references), nested LUTs ($> \max(64, 2 \times \text{Ghidra})$), and length blowups ($> \max(3 \times \text{Ghidra}, 2400)$). Gate 2 runs `16` corpus + `8` fresh inputs in Stage 0 and `12` dictionary + `20` corpus + `20` fresh inputs in Stages 2–3. Gate 4 whitelists C99 `INT*_C`/`UINT*_C` macros and `<fenv.h>` (§6.4).

Formally, Gate 3 defines relative readability gain over Ghidra (`ast_audit.compute_readability_gain`, gated on `valid_normal >= 4` and $\geq 2$ distinct output digests) as

$$g_{\text{read}} = \text{clip}\left(\frac{m_{\text{cand}} - m_{\text{ghidra}}}{\max(1 - m_{\text{ghidra}}, 0.15)} - 0.25 \max(0, \Delta \text{ gotos}), 0, 1\right) \cdot 0.5^{a_{\text{ghidra}}},$$

while evaluation tables separately report **AST-Read** (`verifier/r2i.py`, 8 deterministic penalties on $[0, 100]$, inspired by R2I [6]). Flagship Stages 2–3 (`--v5_reward`) optimize $R_{\text{v5}} = \mathbb{1}[\text{compiled}] \cdot \text{clip}(S_{\text{v5}}, 0, 1)$, where

$$S_{\text{v5}} = 0.10 + 0.55p_{\text{behav}} + 0.18m + 0.17\mathbb{1}[m = 1 \wedge \neg \text{ low_ent}]g_{\text{read}} - \min(0.32, 0.08n_{\text{inv}}) - 0.15\mathbb{1}[\text{asan_norm}],$$

augmented with graded same-TU signature checks, a concise-solution bonus (`+0.08` in Stage 3), and a budget-forcing penalty (`-0.10` in Stage 3). Stage 0 optimized the four-term objective

$$R_{\text{v4}} = \mathbb{1}[\text{compiled}] \cdot \text{clip}(0.10 + 0.70p_{\text{behav}} + 0.20\mathbb{1}[m = 1 \wedge \neg \text{ low_ent}]g_{\text{read}} - \min(0.32, 0.08n_{\text{inv}}), 0, 1),$$

with a mild linear `think_len_penalty` (`0.06` above 2,200 tokens).

# 4 Corpus, Training, and Test-Time Effort Scaling

## 4.1 Unified 5-Layer Leak-Free v4 Corpus

We construct a unified training corpus (`datasets_built/train_rl_v4.jsonl`) combining 5,059 training tasks and 232 held-out development tasks (`64` sampled for online dev selection) across nine slices: synthetic algorithmic C (`synth_algo_v3`, 1,994), real-world Ghidra decompilations (`ghidra100k_v3`, 960), open-source ExeBench (`exebench_real_v3` 792 + legacy `exebench` 342 = 1,134), Crash-Parity vulnerabilities (`crash_parity`, 385), cross-ISA ARM64 routines (`v2_arm64_core`, 272), rich-ABI and struct tasks (`train_rich_abi` 148 + `train_struct` 142 = 290), and disjoint post-cutoff functions (`zerocontam`, 24), balanced across `-O0` (1,402), `-O1` (1,093), `-O2` (1,459), and `-O3` (1,105).

Every training candidate passes a **5-layer leakage audit** against all 10 evaluation files (`v4_leakage_audit.json`): (1) exact `task_id` exclusion, (2) normalized `ref_code` SHA-256 exclusion, (3) normalized `ghidra_pseudo` SHA-256 exclusion, (4) source-repository blocklist (`148` blocked repos), and (5) 5-gram token-shingle Jaccard $< 0.70$. Filtering historical v2 rows into v3/v4 dropped 170 near-duplicates (`167` with 5-gram Jaccard $\geq 0.70$ and `3` exact Ghidra matches), yielding `CLEAN_ZERO_OVERLAP`: zero overlaps across all five layers (`max_shingle_jaccard` = 0.6825). For binary-backed tasks, ELFs are stripped at link time (`-Wl,--strip-all` + `--version-script`) and decompiled with headless Ghidra 12.2 to extract strictly binary-available `.rodata` constants, `stack_layout`, `param_regs`, and stripped `asm`.

## 4.2 Model Family, Warm-Start Lineage, and GSPO Training

All models are rank-32 LoRA adapters (`all-linear`, 434 SafeTensors tensors, 1,415.75 MB) on Inkling-2-Mini, trained with zero-KL GSPO (cosine LR decay to $0.2 \times$ peak) on Tinker's free beta tier (zero monetary GPU charge; compute reported via exact rollout and token counts below). During v4 training, rollouts mix prompt regimes (`nosig_prob = 0.65`, `param_regs_prob = 0.80`, `asm_prob = 0.50`, `rodata_drop_prob = 0.35`, `hf_dialect_prob = 0.45`, upweighted hard tasks `hard_boost = True`, and adversarial fuzz refresh every 20 steps) so a single checkpoint generalizes across Tracks A/B/C and cross-ISA targets.

**Warm-start lineage & non-Zero-Contam OOD-276 audit.** Stage 0 warm-started from a clean-v3 checkpoint (`4,381` tasks, zero overlap) descending from an earlier v2 precursor. To confirm OOD gains do not depend on Zero-Contam template sharing, we audit our flagship `Rosetta` ($e = 0.95$) directly on the strictly non-Zero-Contam **OOD-276** subset (`RealWorld-CVE` 96 + `Crash-Parity` 60 + `ARM64 ExeBench/CP` 120): `Rosetta` reaches 244/276 (88.41%) vs. 86.23% for `Base`, 85.14% for Raw Ghidra, 85.14% for raw Astra, and 73.19% for raw Opus, while strictly blind `Rosetta-Repair` reaches 264/276 (95.65%). We also report from-scratch clean-v3 checkpoints (`v3_fresh_s220`, §6.6).

1. **Rosetta, Stage 0 GSPO (`rl_v4_think_s100`, Figure 2):** Thinking GSPO ($e = 0.35$, `max_tokens = 4096`, `lr = 2e-5`, `temperature = 0.7`, batch $12 \times 8 = 96$ rollouts/step, 100 steps = 9,600 rollouts / 8.44M generated tokens, seed 42). Selected on held-out dev combined reward at Step 60: blind dev exact match rose from 78.12% to 85.94%, and 4K cutoffs dropped $9\times$ from 14.06% to 1.56%.
2. **Rosetta-Fast (`rl_v4_direct_s140`, Figure 2):** Direct zero-thinking GSPO adapter ($e = 0.00$, `max_tokens = 1600`, 140 steps = 17,920 rollouts / 4.37M generated tokens, seed 77). Selected at Step 40: blind dev exact match rose from 67.19% to 75.00% at 252–319 tokens/fn.
3. **Rosetta-Repair (strictly blind 3-turn CEGAR, same `Rosetta` weights):** Optional 3-turn counterexample-guided repair loop [28] running on the exact flagship `Rosetta` adapter (no separate weights) with `--no_signature` enforced across **all three turns**. Starting from the blind Turn-1 output ($e = 0.55$), any candidate failing a disjoint **48-input** symmetric-ASan binary-only probe (`split="cegar_probe"`, 24 binary-dictionary + 6 boundary + 18 random, `seed = 77777`, zero overlap with `corpus_eval` or unit tests) receives compiler diagnostics, sanitizer traces, or concrete counterexample mismatches for up to two blind repair turns ($e = 0.55$), retaining strictly non-regressing candidates. Always reported separately in italics.

## 4.3 Three-Stage Post-Training, Budget Forcing, and Effort Scaling

Starting from Stage-0 GSPO (`rl_v4_think_s100`, 5,059 tasks), our flagship `Rosetta` checkpoint completes three additional post-training stages (total compute across thinking stages: **65.44M generated tokens** / 32,480 rollouts; **69.81M** incl. `Rosetta-Fast`): (1) **Decomp-SDPO** [12], [13] (`80` steps, 1,920 rollouts, 3.87M tokens, student initialized from Stage-0 Step 100 `final_state`, best Step 60 `0.8989` dev reward), distilling top-$K$ forward KL from a frozen Step-60 teacher conditioned on **privileged** ground-truth `ref_code` and `sig_proto` plus execution counterexamples back into the blind student; (2) **KL-anchored GSPO** (`60` steps, 10,744 rollouts incl. 383 DAPO top-up groups, 21.38M tokens, `kl_coef = 0.04` anchored to frozen Step 60, reaching `90.75%` OOD-454 at $e = 0.55$); and (3) **Length-calibrated KL-GSPO** (`60` steps, 10,216 rollouts incl. 317 DAPO top-up groups, 31.75M tokens, best Step 45, `kl_coef = 0.035`, `concise_bonus = 0.08`, `bf_penalty = 0.10`, multi-effort `0.35/0.55/0.75/0.95`) on our expanded 5,908-task corpus (`train_rl_v8.jsonl`), which augments the 5,059 base tasks with 849 fresh synthetic Ghidra-decompiled tasks (string FSMs, `.rodata` LUTs, C-string array ABIs, heap builders). **Benchmark-guided development disclosure:** those four synthetic families were designed after inspecting error buckets on HumanEval (Track B / FullABI) and MBPP, whereas all four OOD-454 splits (`RealWorld-CVE`, `Zero-Contam`, `Crash-Parity`, `ARM64`), `GitHub-2025`, and `ExeBench` were untouched during Stage-3 corpus design. Our 5-layer leakage audit (`CLEAN_ZERO_OVERLAP`, `0` overlaps across all 10 eval splits, `max_shingle_jaccard_new` = 0.2857, full-corpus max = 0.6825) certifies zero duplicate or near-duplicate rows. This is a distinct claim from zero benchmark-guided family selection, whose HumanEval-vs.-OOD trade-off is isolated directly in §6.6.

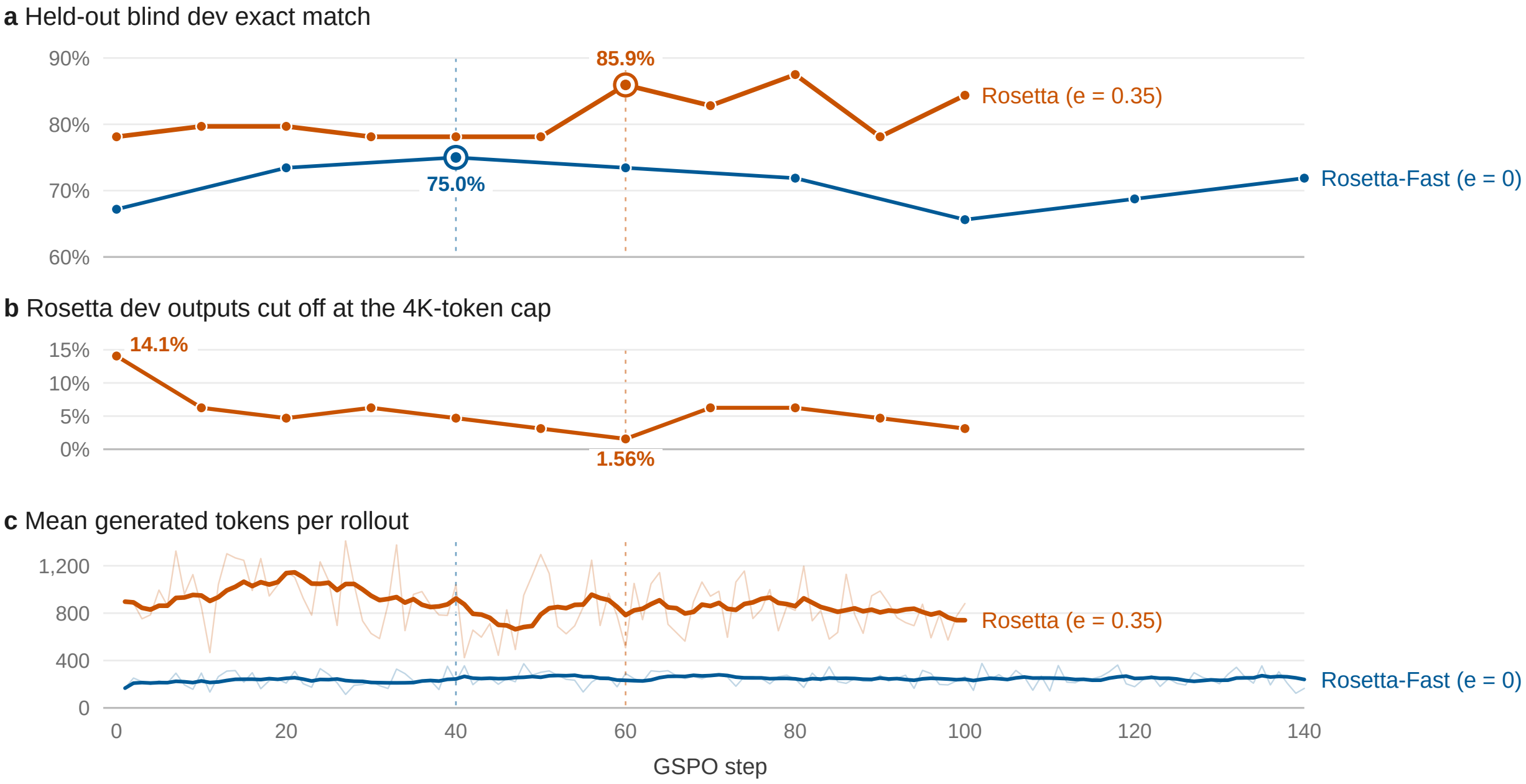

**Figure 2: a:** Held-out 64-task blind dev exact match for Rosetta (thinking GSPO) and Rosetta-Fast (direct GSPO); rings mark the selected checkpoints (Step 60 and Step 40), also traced by the dotted guides in every panel. **b:** Thinking-mode RL cuts 4K truncation/forbidden failures 9.0× (14.1% → 1.56%). **c:** Mean generated tokens per rollout (faint: per step; solid: 9-step moving average).

At inference time, `Rosetta` pairs a single checkpoint with native effort scaling ($e = 0.35, 0.55, 0.95$), unclipped 6,000-character disassembly, ABI prompt rules, and single-trajectory `s1`-style budget forcing (Figure 3): whenever a chain hits `max_tokens` before emitting end-of-thinking token `200004`, we append a fixed closing cue plus token `200004` and decode up to `1,600` C tokens greedily (`temperature = 0.0`, zero retries, zero oracle feedback). Crucially, evaluating the exact same untrained `Inkling-2-Mini` backbone with identical budget forcing and ABI prompt rules (`Base`) isolates the RL contribution directly: without RL, raising effort from $e = 0.35$ to $e = 0.95$ **degrades** Track B accuracy from 76.83% to 72.87% as tokens surge from 5,423 to 14,402 and 476/656 outputs hit the budget ceiling.

## 5 Experimental Setup

**Evaluation tracks.** We evaluate HumanEval-Decompile ($N = 656$, 164 tasks × `-O0`..`-O3`) under three separated tracks: **Track A** (frozen public HuggingFace Ghidra dialect text only, zero-signature, no binary/asm), **Track B** (stripped ELF binaries decompiled locally with free Ghidra 12.2 + `.rodata`/`stack_layout`/`param_regs`/`asm`, zero-signature; note upgrading from HF Ghidra to Ghidra 12.2 itself lifts raw recompilable Ghidra baselines), and **Track C** (ground-truth signature upper bound).

**Eight-benchmark suite ($N = 1,481$; `494` unique functions) and OOD-454 (`169` unique functions).** Beyond HumanEval (656), we evaluate seven benchmarks: MBPP (200, `O0`/`O2`), GitHub-2025 (41 real C functions), ExeBench (130 open-source test functions), Zero-Contam (118 freshly synthesized functions), Crash-Parity (60 CWE memory-safety functions across `O0`/`O2`), ARM64 Cross-ISA (180 AArch64 cross-compiled routines of `60` Zero-Contam, `40` Crash-Parity, and `80` ExeBench functions), and RealWorld-CVE (96 = `48` CVE-modeled vulnerable C functions across 16 historical CVEs + `48` library-derived benign functions). All cached 6.7B open baselines and Raw Ghidra were re-scored on the 44 rich-ABI HumanEval tasks under the current verifier, giving uniform **1,481/1,481** coverage across every system (disclosing that 6.7B baselines ran in 4-bit `Q4_K_M` with `max_tokens = 448` and without `extra_deps` struct headers).

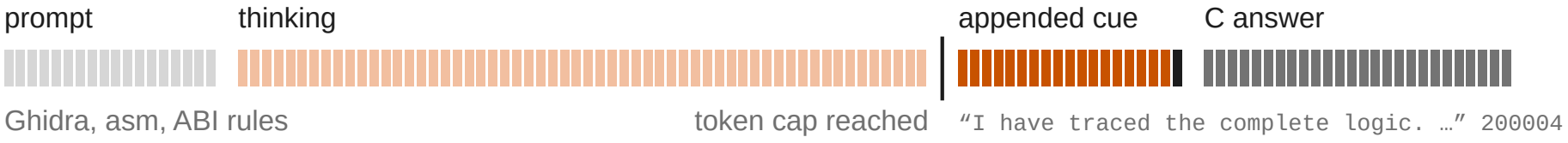

| effort | tokens / fn | cap reached |
| --- | --- | --- |
| e = 0.35 | 2,048 | 63 / 656 |
| e = 0.55 | 2,942 | 83 / 656 |
| e = 0.95 | 8,783 | 241 / 656 |

**Figure 3:** Single-trajectory budget forcing in Rosetta (schematic, not to scale). If the thinking trace reaches the token cap before emitting end-of-thinking token `200004`, the fixed cue `"I have traced the complete logic. Final clean C function:"` and token `200004` are appended, and up to 1,600 C tokens are decoded greedily ($T = 0$) in the same trajectory: one pass, no retries, no oracle feedback. Right: mean generated tokens per function and how often the cap is reached on HumanEval Track B ($N = 656$) at each effort level.

**Baselines, prompts, and statistical tests.** We evaluate Raw Ghidra, LLM4Decompile-6.7B, AutoDecompiler-6.7B, SK2Decompile-6.7B, untrained Inkling-2-Mini (`Base`, evaluated with **identical budget forcing** across Track B, all 8 benchmarks at $e = 0.35$, and OOD-454 at $e \in \{0.35, 0.95\}$), flagship open-weight thinking models on OOD-454 (**GLM-5.4** `~750B`, **DeepSeek-V4.1-Flash** `552B`, and **DeepSeek-V4-Pro** `1.6T`, all evaluated via hosted API with `reasoning_effort = "high"`, `temperature = 0`, and `max_tokens = 65,536` so hosted APIs are not artificially truncated in the absence of local budget forcing), and live proprietary frontier APIs, namely **Claude Opus 5.5** (`anthropic/claude-opus-5-5`, `329–522` avg. output tok) and **GPT-6 Astra** (`openai-codex/gpt-6-astra`, `311–452` avg. output tok), with zero API errors under the same extractor and verifier. All proprietary frontier models produced 13.7–28.3× fewer output tokens than `Rosetta` ($e = 0.95$, `6.7K–9.5K` tok). We explicitly analyze both raw harness scores and `typedef`-deduplicated scores in §6.4. Because compiler optimization levels and cross-ISA builds replicate underlying C functions (`164` HE problems, `169` OOD functions, `494` 8-Bench functions), we report **paired, function-clustered bootstrap 95% CIs for the difference** (5,000 cluster resamples) and **paired cluster-level sign-flip permutation $p$-values** ($p_{\text{cluster}}$, 20,000 permutations) alongside exact task-level McNemar tests [30] with Holm-Bonferroni correction [31].

**Reasoning settings.** Local single-pass runs used `temperature = 0`. `Rosetta` uses Inkling-2-Mini's native effort dial ($e = 0.35, 0.55, 0.95$) with budget forcing; `Rosetta-Fast` answers directly ($e = 0$); strictly blind `Rosetta-Repair` runs up to two zero-signature binary-oracle CEGAR repair turns on failing Turn-1 candidates using the same `Rosetta` weights ($e = 0.55$); the independent `Qwen3.8-27B` security auditor and readability judge run at `temperature = 0`. Claude Opus 5.5 and GPT-6 Astra run with `--thinking medium` (API default temperature). LLM4Decompile-6.7B, AutoDecompiler-6.7B, and SK2Decompile-6.7B have no reasoning mode.

# 6 Experimental Results

## 6.1 Test-Time Effort Scaling

Table 2 summarizes our headline single-pass blind effort-scaling ladder. Two contrasts stand out immediately. First, at the **exact same effort setting** ($e = 0.35$) and identical budget-forcing prompt on stripped binaries (Track B), `Rosetta` reaches 85.37% vs. 76.83% for untrained `Base` (+8.54 pts, paired 164-problem clustered 95% CI `[+4.88, +12.35]`, $p_{\text{cluster}} < 10^{-4}$) while generating **2,048 vs. 5,423 tokens/fn** (2.65× fewer tokens); raising `Base` to $e = 0.95$ **degrades** accuracy to 72.87% at 14,402 tokens/fn. Second, medium ($e = 0.55$, 2,942 tok/fn) and high ($e = 0.95$, 8,783 tok/fn) effort both achieve 86.59% Re-exe, while high effort numerically improves strict differential-fuzz agreement from 81.40% to 83.54% (+2.13 pts, clustered 95% CI `[-0.91, +5.18]`, crossing zero), illustrating concretely why both unit-test Re-exe and strict fuzz agreement must be reported. Across all 1,481 functions, scaling effort from $e = 0.00$ (`Rosetta-Fast`) through $e = 0.55 \rightarrow 0.95$ improves pooled accuracy across every benchmark suite (with minor per-split variance on Crash-Parity and ARM64 between $e = 0.55$ and $e = 0.95$, Table 4), reaching 81.09% on 8-Bench (+7.90 pts over BF `Base`, 494-function clustered 95% CI `[+5.56, +10.31]`, $p_{\text{cluster}} < 10^{-4}$) and 91.41% on OOD-454.

## 6.2 HumanEval-Decompile Single-Pass SOTA vs. Published Decompilers

Table 3 and Figure 4 compare the Rosetta family against published open-weight and frontier decompilers on HumanEval-Decompile ($N = 656$). On stripped binaries (Track B), blind `Rosetta` reaches 86.59% Re-exe / 83.54% strict fuzz at $e = 0.95$ (164-problem clustered 95% CI [82.8, 90.1]) and 86.59% at $e = 0.55$, outperforming apples-to-apples untrained `Base` (72.87% high, $p = 1.40 \times 10^{-13}$; 76.83% low, $p = 2.23 \times 10^{-8}$), DeepSeek-V4 single-pass on paid IDA Pro (71.95%) by +14.64%, and SK2Decompile-6.7B on paid IDA Pro (69.0%) by +17.59% (note AutoDecompiler [5] also reports 93.75% for DeepSeek-V4 + multi-turn agent harness on IDA Pro). Zero-thinking `Rosetta-Fast` (73.63% at 315 tok/fn) and text-only Track A `Rosetta` (78.20% Re-exe / 74.09% fuzz, +19.21% above SK2Decompile-6.7B on Track A, $p = 3.95 \times 10^{-24}$) both also exceed single-pass DeepSeek-V4 on paid IDA Pro. Broken down by optimization level (Figure 5), `Rosetta` ($e = 0.95$) retains 86.6% even at `-O3`, +23.2 points above `Base` ($e = 0.95$, 63.4%).

| Model / Effort | Track B Re/Fz | B Tok | Track A Re | 8-Bench (1,481) | 8B Tok | OOD-454 |
|---|---|---|---|---|---|---|
| Base ($e = 0.35$, BF, no RL) | 76.83/77.74 | 5,423 | 63.41% | 73.19% | 3,555 | 86.56% |
| Base ($e = 0.95$, BF, no RL) | 72.87/75.61 | 14,402 | — | — | — | 87.67% |
| Rosetta-Fast ($e = 0.00$) | 73.63/69.05 | 315 | 64.18% | 69.95% | 252 | 83.48% |
| Rosetta ($e = 0.35$, low) | 85.37/81.55 | 2,048 | — | — | — | — |
| Rosetta ($e = 0.55$, med) | **86.59**/81.40 | 2,942 | 76.98% | 79.47% | 2,115 | 89.87% |
| **Rosetta ($e = 0.95$, high)** | **86.59/83.54** | 8,783 | **78.20%** | **81.09%** | 7,861 | **91.41%** |
| *Rosetta-Repair (blind 3-turn)* | — | — | *88.87%* | *90.48%* | *3,555* | *95.59%* |

**Table 2:** Test-time effort-scaling ladder on free Ghidra (Track B: Ghidra 12.2 + asm; Track A / 8-Bench: HF Ghidra / Ghidra 12.2; $N = 1,481$ uniform across all models). Non-italic rows are strictly blind single-pass (greedy pass@1, zero retries) with identical budget forcing (`BF`); italic row reports strictly blind (`--no_signature`) 3-turn CEGAR separately.

### 6.3 Full Eight-Benchmark Suite and Compute Pareto Frontier

Table 4, Figure 6, and Figure 7 report complete results across all 1,481 functions (uniform 1,481/1,481 across every system). Blind single-pass `Rosetta` ($e = 0.95$) attains 81.09% strict fuzz exact match (1,201/1,481; 494-function clustered 95% CI [78.0%, 83.9%]), beating SK2Decompile-6.7B (57.60%) by +23.49 pts ($p = 5.50 \times 10^{-68}$) and budget-forced `Base` ($e = 0.35$, 73.19%) by +7.90% ($p = 3.63 \times 10^{-18}$), while reaching 90.5% Re-exe on MBPP. Even at medium effort ($e = 0.55$, 2,115 tok/fn), `Rosetta` reaches 79.47% (+6.28 pts over BF `Base` in 40% fewer tokens). Zero-thinking `Rosetta-Fast` (69.95% at 252 tok/fn) runs in 14.1× fewer tokens than BF `Base`, while strictly blind 3-turn `Rosetta-Repair` lifts pooled 8-benchmark accuracy to 90.48% (1,340/1,481; clustered CI [88.3%, 92.6%], $p = 2.10 \times 10^{-43}$ vs. Turn 1).

### 6.4 Head-to-Head vs. Frontier Models and Memorization Forensics

Table 5 and Figure 8 compare 26.4B (3.4B-active) `Rosetta` against Raw Ghidra, untrained `Base`, flagship open-weight thinking models (`~750B` GLM-5.4, `552B` DeepSeek-V4.1-Flash, and `1.6T` DeepSeek-V4-Pro evaluated uncapped at `max_tokens = 65,536` with `reasoning_effort = "high"`), Claude Opus 5.5, and GPT-6

| System | Decompiler | Setting | Re-exe | Re-com | O0/O1/O2/O3 | Fuzz | AST-Read |
|---|---|---|---|---|---|---|---|
| Raw Ghidra (HF) | Ghidra | Track A (local) | 28.66% | — | — | 35.98% | 27.5 |
| Raw Ghidra 12.2 | Ghidra 12.2 | Track B (local) | 49.85% | — | — | 66.01% | 28.0 |
| LLM4Decompile-6.7B (Q4) | Ghidra | Track A (local) | 47.26% | — | — | 45.88% | **91.8** |
| SK2Decompile-6.7B (Q4) | Ghidra | Track A (local) | 58.99% | — | — | 57.47% | 89.7 |
| GPT-5.6 | IDA Pro | 1-pass (pub.) | 60.1% | — | — | — | — |
| AutoDecompiler-30B | Ghidra | 3-turn (pub.) | 64.1% | — | — | — | — |
| Codex | Agent harness | Multi-turn (pub.) | 66.3% | — | — | — | — |
| SK2Decompile-6.7B | IDA Pro | 1-pass (pub.) | 69.0% | — | — | — | — |
| DeepSeek-V4 | IDA Pro | 1-pass (pub.) | 71.95% | — | — | — | — |
| DeepSeek-V4 + Harness | IDA Pro | Multi-turn (pub.) | 93.75% | — | — | — | — |
| Base ($e = 0.95$, BF, no RL) | Ghidra 12.2 | Track B blind | 72.87% | 79.57% | 80.5/76.2/71.3/63.4 | 75.61% | 56.6 |
| Base ($e = 0.35$, BF, no RL) | Ghidra 12.2 | Track B blind | 76.83% | 83.69% | 87.2/78.1/68.9/73.2 | 77.74% | 63.4 |
| Rosetta-Fast ($e = 0.00$) | Ghidra 12.2 | Track B blind | 73.63% | 95.43% | 89.6/73.8/67.7/63.4 | 69.05% | 83.0 |
| Rosetta ($e = 0.95$) | Ghidra (HF) | Track A blind | 78.20% | 94.66% | 88.4/81.7/73.2/69.5 | 74.09% | 83.6 |
| Rosetta ($e = 0.35$) | Ghidra 12.2 | Track B blind | 85.37% | 96.80% | 93.3/87.2/81.7/79.3 | 81.55% | 85.5 |
| Rosetta ($e = 0.55$) | Ghidra 12.2 | Track B blind | **86.59%** | 96.34% | 93.9/89.6/82.9/79.9 | 81.40% | 85.6 |
| **Rosetta ($e = 0.95$)** | Ghidra 12.2 | Track B blind | **86.59%** | **97.26%** | 92.7/86.0/81.1/86.6 | **83.54%** | 85.9 |

**Table 3:** HumanEval-Decompile ($N = 656$, full 656/656 across all local rows) vs. published open-weight and IDA Pro anchors [4], [5]. All Rosetta rows are strictly blind single-pass (pass@1); bold marks best single-pass value per column.

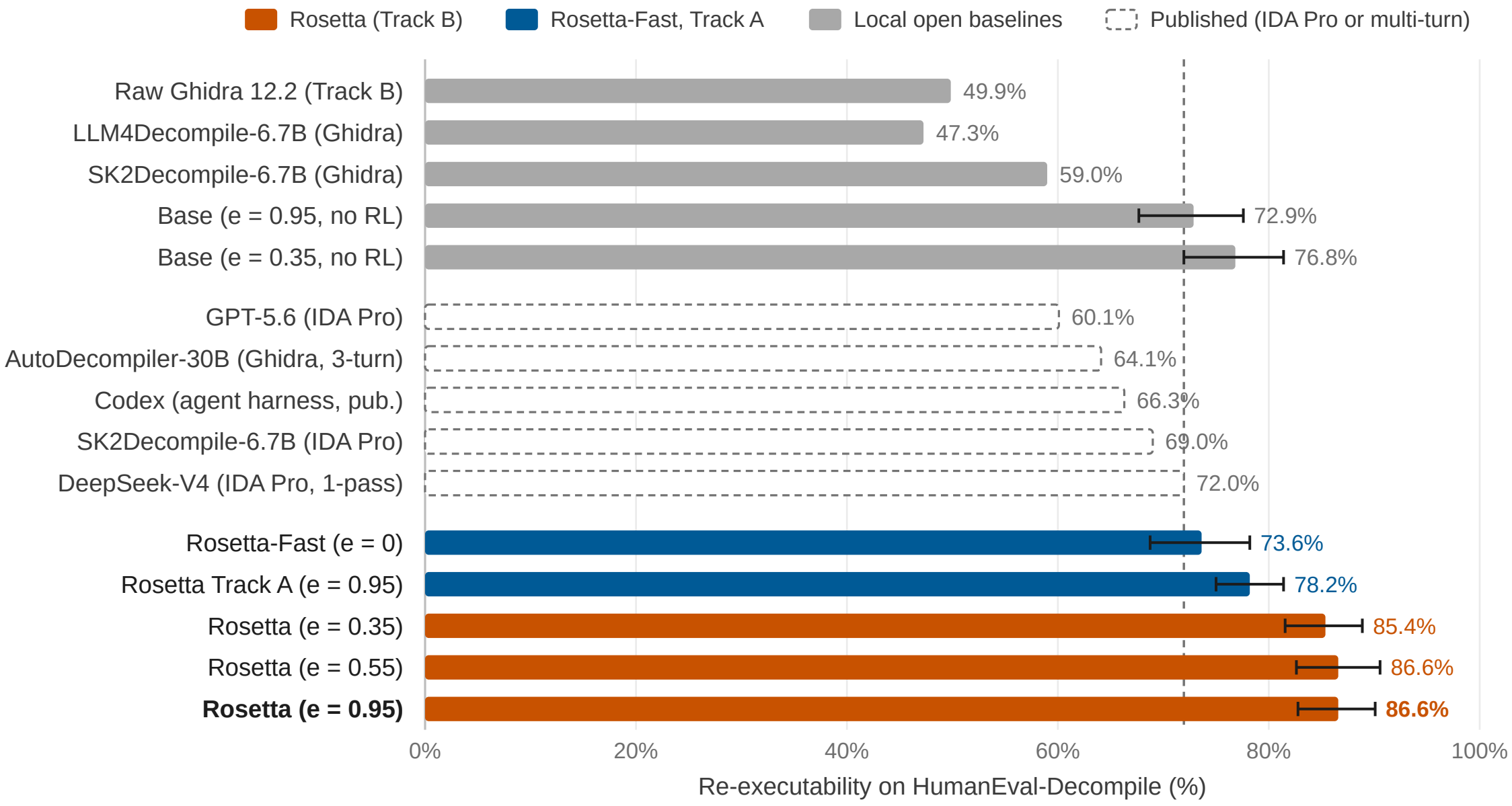

**Figure 4:** Single-pass blind HumanEval-Decompile re-executability ($N = 656$) against local open baselines and published decompilers (dashed outlines: results reported by the original papers on IDA Pro or with multi-turn repair). Rosetta rows decompile stripped binaries with free Ghidra 12.2 (Track B) unless marked Track A. The dashed vertical line extends the best published result, DeepSeek-V4 on IDA Pro (71.95%).

Astra on OOD-454 ($N = 454$, `169` unique functions). Under our strict zero-redeclaration blind harness, `Rosetta` ($e = 0.95$) reaches 91.41% (415/454; 169-function clustered 95% CI [87.9%, 94.5%]), beating apples-to-apples untrained `Base` (87.67%, +3.74%, paired 169-function clustered 95% CI `[+0.66, +6.77]`, $p_{\text{cluster}} = 0.0190$; task-level McNemar $p = 0.0095$, Holm-adjusted $p = 0.0379$) and raw Claude Opus 5.5 (82.82%, +8.59 pts, clustered 95% CI `[+3.03, +14.16]`, $p_{\text{cluster}} = 0.0038$), while the raw edge over GPT-6 Astra (88.55%, +2.86 pts, clustered 95% CI `[-0.66, +6.32]`, $p_{\text{cluster}} = 0.145$) is not statistically significant.

Against flagship open-weight thinking models evaluated on identical Ghidra inputs (`0` API errors, `max_tokens = 65,536` so hosted models are not penalized by the absence of local budget forcing), `Rosetta` ($e = 0.95$, `26.4B` / `3.4B` active, 91.41%) outperforms raw `~750B` GLM-5.4 (86.34%, +5.07 pts, clustered 95% CI `[+1.74, +8.59]`, $p_{\text{cluster}} = 0.0067$) and ties GLM-5.4 after stripping duplicate `RealWorld-CVE` struct

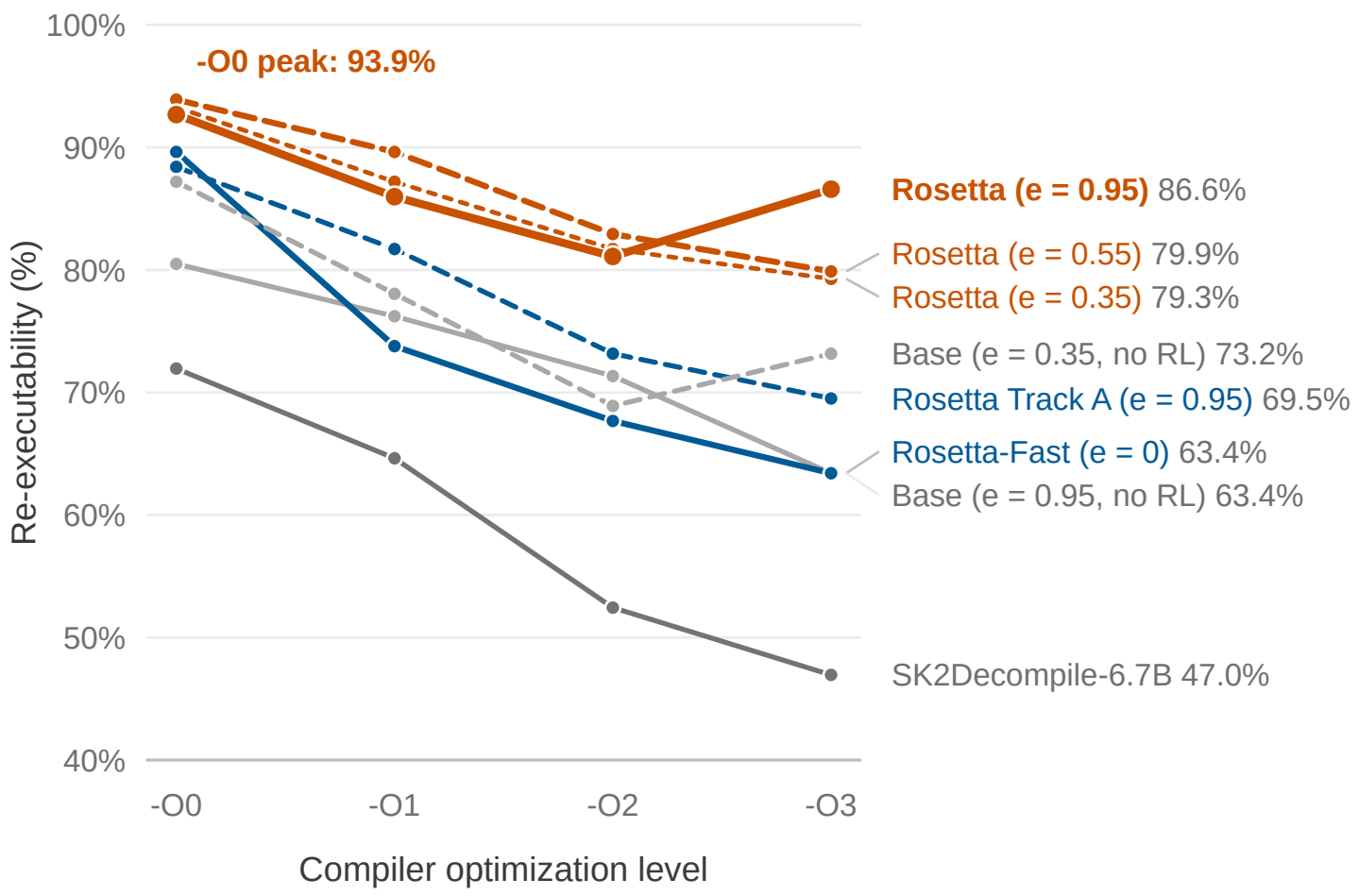

**Figure 5:** HumanEval-Decompile re-executability per compiler optimization level (164 functions each). Rosetta ($e = 0.95$) retains 86.6% at `-O3`, 23.2 points above untrained Base ($e = 0.95$).

| System | HE Track A (Re/Fz) | MBPP | GH25 | ExeB | ZCon | CP | ARM64 | CVE | Full (1,481) | AST-Read |
|---|---|---|---|---|---|---|---|---|---|---|
| Raw Ghidra | 28.7/36.0 | 37.5/39.0 | 41.5 | **85.4** | **95.8** | 86.7 | 86.7 | 86.5 | 57.12 | 28.0 |
| AutoDecomp-6.7B | 33.4/32.3 | 55.5/50.5 | 46.3 | 59.2 | 22.0 | 43.3 | 38.9 | 18.8 | 37.07 | 85.5 |
| LLM4Decomp-6.7B | 47.3/45.9 | 68.5/65.0 | 51.2 | 53.1 | 33.1 | 46.7 | 44.4 | 24.0 | 46.66 | **92.9** |
| SK2Decomp-6.7B | 59.0/57.5 | 71.5/66.5 | 65.9 | 66.9 | 49.2 | 63.3 | 58.9 | 28.1 | 57.60 | 90.6 |
| Base ($e = 0.35$, BF) | 63.4/63.6 | 81.5/72.0 | 58.5 | 81.5 | 91.5 | 90.0 | 87.8 | 76.0 | 73.19 | 65.5 |
| Rosetta-Fast ($e = 0$) | 64.2/58.2 | 78.5/68.5 | **78.0** | 81.5 | 88.1 | **91.7** | 81.1 | 77.1 | 69.95 | 85.2 |
| Rosetta ($e = 0.55$) | 77.0/72.1 | 89.0/79.0 | 73.2 | 83.1 | 91.5 | **91.7** | **88.9** | 88.5 | 79.47 | 86.7 |
| **Rosetta ($e = 0.95$)** | **78.2/74.1** | **90.5/79.5** | **78.0** | 83.8 | **95.8** | 90.0 | 88.3 | **92.7** | **81.09** | 86.2 |
| *Rosetta-Repair (blind)* | *88.9/88.1* | *95.5/90.0* | *80.5* | *88.5* | *94.9* | *90.0* | *96.7* | *97.9* | *90.48* | *86.9* |

**Table 4:** Full eight-benchmark evaluation ($N = 1,481$ frozen functions uniformly across all systems; `494` unique functions). HumanEval (Track A) and MBPP list `Re-exe/Fuzz`; all other columns report strict differential fuzz exact match (%). Bold marks best among blind/baseline rows; italic row shows strictly blind 3-turn `Rosetta-Repair`.

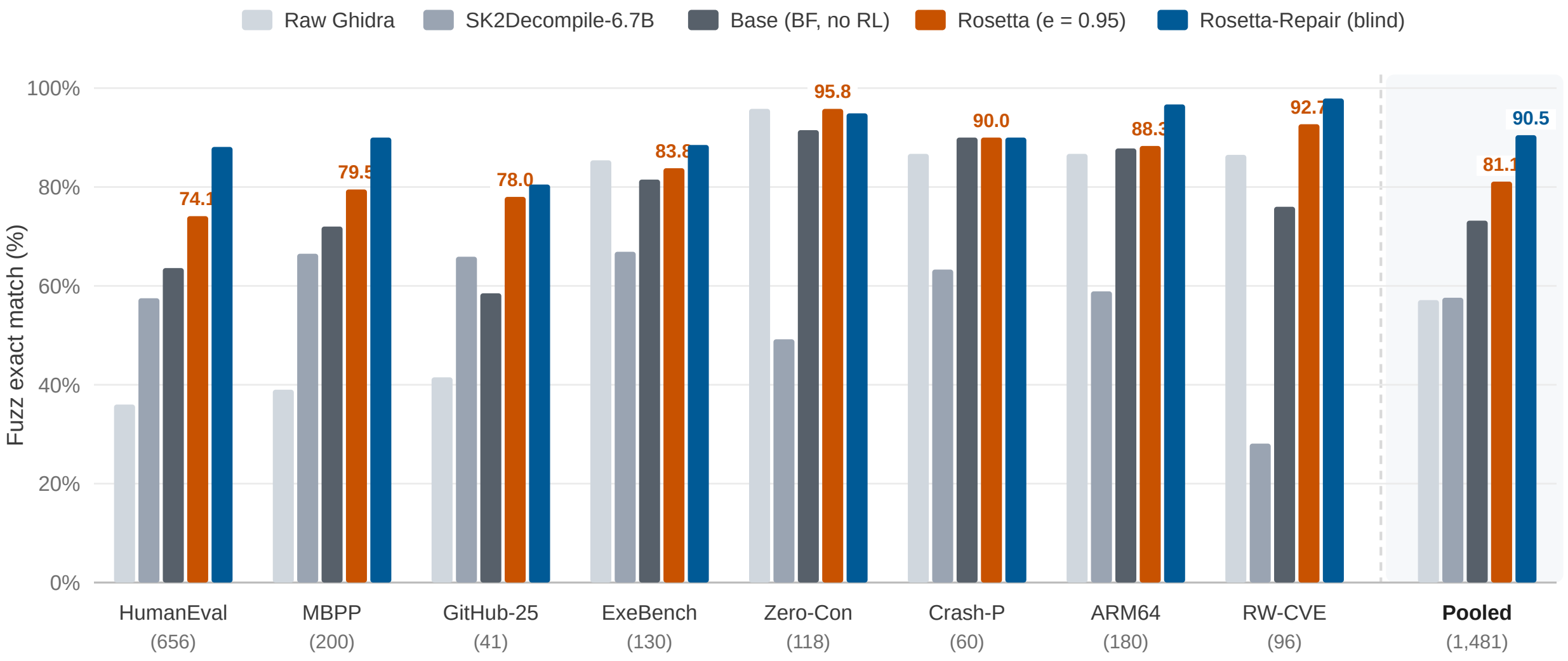

**Figure 6:** Strict differential-fuzz exact match (%) across all eight frozen benchmarks (function count in parentheses) and pooled over all 1,481 functions uniformly across every system. Orange bars: blind single-pass Rosetta ($e = 0.95$, exact value printed above each bar); blue bars: optional strictly blind 3-turn Rosetta-Repair loop on the same Rosetta weights.

`typedef`s (`91.41%` vs. `91.41%`, `415/454` each, $p_{\text{cluster}} = 1.00$), at `28`× smaller total size. Against `552B` (`16B` active) DeepSeek-V4.1-Flash (92.51% raw, 93.39% dedup) and `1.6T` (`49B` active) DeepSeek-V4-Pro (93.17%, raw = dedup), `Rosetta` sits within `1.10–1.98` pts with no statistically detectable difference at 169-function clustering (vs. V4.1-Flash dedup: `-1.98` pts, 95% CI `[-4.67, +0.66]`, $p_{\text{cluster}} = 0.189$; vs. V4-Pro: `-1.76` pts, 95% CI `[-4.13, +0.45]`, $p_{\text{cluster}} = 0.183$), while using fewer average tokens than V4-Pro (`6,704` vs. `7,712` tok/fn) and scoring higher on AST readability (`87.9` vs. `72.9` for V4.1-Flash and `81.1` for V4-Pro). Adding the strictly blind 3-turn `Rosetta-Repair` loop (`95.59%`, `434/454`) surpasses every single-pass model tested, open and proprietary alike.

Note also that untouched Raw Ghidra already scores 88.99% on OOD-454 (at 24.9 AST-Read vs. 87.9 for `Rosetta`). After fixing our AST invention counter to whitelist C99 `INT*_C`/`UINT*_C` macros, `<fenv.h>`, and local `#define` macros (which previously caused false-positive callee counts on Astra and Opus), every frontier API, open-weight thinking model, and `Rosetta` exhibits `0` invented callees on OOD-454 (total invented symbols: Astra **2**, V4-Pro **2**, Opus 3, `Rosetta` 3, V4.1-Flash 5, GLM-5.4 12).

Crucially, forensic inspection reveals that **57/57** of Opus 5.5´s RealWorld-CVE build failures (and 13/14 of Astra's) are `typedef redefinition` compile errors triggered because both APIs repeated `typedef struct` blocks copied from the prompt's `Available headers` section while `harness.py` prepended `extra_deps` ahead of the candidate. In a diagnostic sensitivity re-verification stripping **only** redundant `extra_deps typedef`

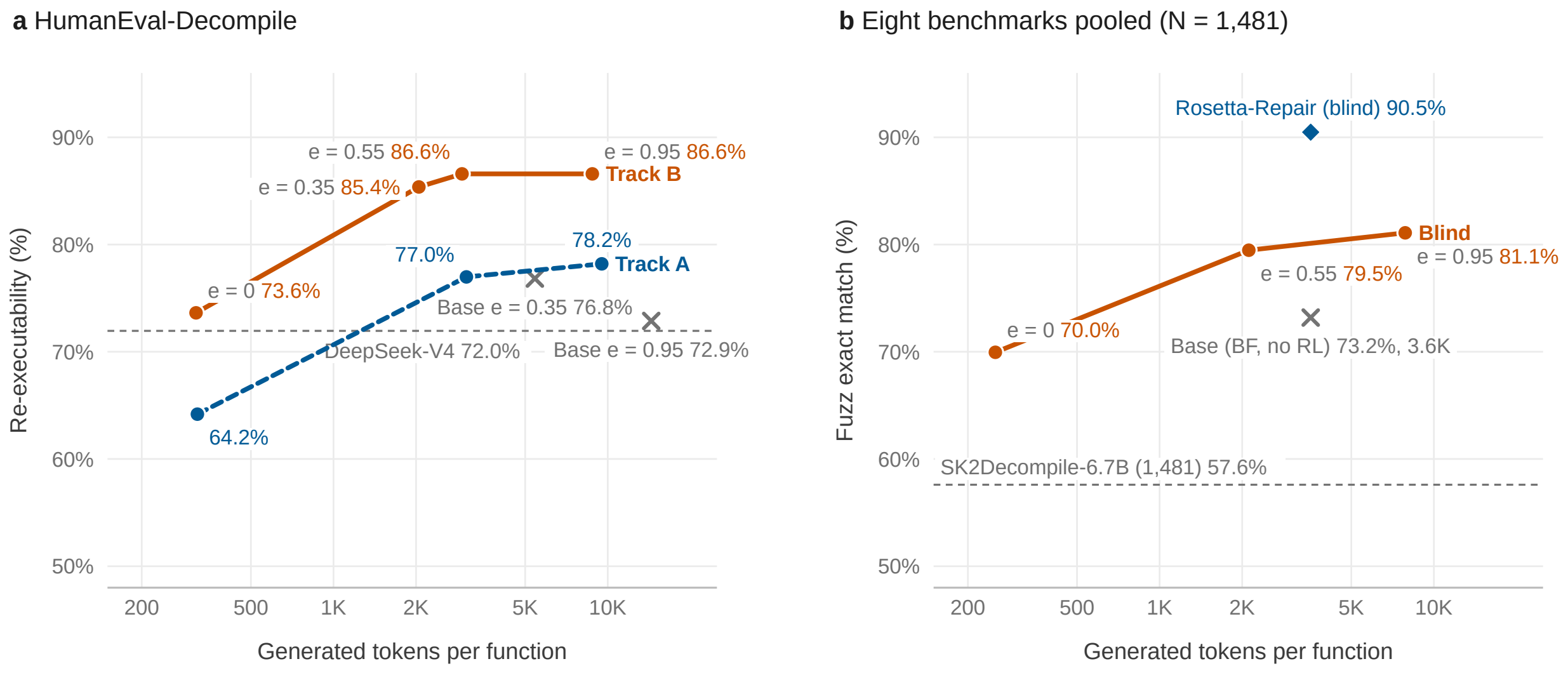

**Figure 7:** Accuracy vs. mean generated tokens per function (log scale). **a:** HumanEval-Decompile re-executability on Track B (solid) and text-only Track A (dashed), running from Rosetta-Fast ($e = 0$) through Rosetta ($e = 0.35, 0.55, 0.95$). Crosses show untrained Base at $e = 0.35$ and $e = 0.95$ (degrading at higher budget). **b:** Strict fuzz exact match pooled over the eight benchmarks ($N = 1,481$), with multi-turn Rosetta-Repair as a diamond.

copies (`RealWorld-CVE`: Opus 5.5 40.62% → 97.92% [`94/96`], Astra 83.33% → 96.88% [`93/96`]), 3.4B-active `Rosetta` ($e = 0.95$, 91.41%) matches GPT-6 Astra numerically (91.41%; no statistically detectable difference, which does not establish equivalence) and trails Claude Opus 5.5 (94.93%, exact McNemar $p = 0.0052$). Because `Rosetta` and the frontier APIs operate under different native reasoning budgets (13.7–28.3× more output tokens for `Rosetta`), this head-to-head is a comparison of systems as run rather than token-matched backbones. Adding the strictly blind 3-turn `Rosetta-Repair` binary-probe loop on the exact same `Rosetta` weights pushes OOD-454 to 95.59% (`434/454`, clustered CI [93.3%, 97.6%]), including 97.92% on RealWorld-CVE (`48/48` CVE crashes kept, `0.0%` Crash Absence) and 96.67% on ARM64 (`34/34` crashes kept).

Why does Opus 5.5 lead `Rosetta` ($e = 0.95$) by +13.26% on public HumanEval (99.85% vs. 86.59%) yet only 3.52 pts on deduplicated OOD-454? Auditing exact parameter-name tuple reproduction on stripped `-O0` HumanEval binaries ($N = 164$, Figure 9) shows Claude Opus 5.5 reproduces 133/164 (81.1%) exact parameter tuples verbatim (including 41/57, or 71.9%, rare multi-argument tuples), versus 37/164 (22.6%, 3/57 rare) for `Rosetta`, 35/164 (1/57 rare) for `Rosetta-Fast`, 23/164 (2/57 rare) for untrained `Base` ($e = 0.35$), and 17/164 (2/57 rare) for GPT-6 Astra.

## 6.5 Downstream Security Auditing and Live ASan PoC Recovery

To test downstream security utility without same-family bias, we evaluate an independent cross-family security auditor (`Qwen/Qwen3.8-27B`, `temperature = 0.0`, `--no_sig_proto`, `--strip_spoiler_comments`) over 186 functions comprising 108 vulnerable instances (`60` Crash-Parity + `48` CVE-modeled functions) and 78 benign instances (`48` library-derived + `30` Zero-Contam), enforcing symbolized `func0` stack-frame verification (`llvm-symbolizer`, rejecting any crash originating inside `main()`). As shown in Figure 10, Table 6, and Figure 11, blind single-pass `Rosetta` ($e = 0.95$) yields 78/108 (72.22%) verified PoCs (3.39× Raw Ghidra 23/108 (21.30%), +22 over SK2Decompile-6.7B and AutoDecompiler-6.7B 56/108 (51.85%), +28 over LLM4Decompile-6.7B 50/108 (46.30%), +7 PoCs and +4.1–5.0 F1 over untrained `Base` 71/108 (65.74%)), achieves the highest CWE exact-match among all decompilers (`74.1%`), and sits within 4 PoCs of frontier APIs (`82/108` for both Opus 5.5 and Astra, identical raw and dedup).

## 6.6 Ablations, Readability Judge, Anti-Hacking Audit, and Seed Stability

**Stage-by-stage post-training ablation.** At fixed $e = 0.55$, pure RLVR without SDPO (`v6`) stays flat on OOD-454 (`88.11%`, Track B `85.52%`), whereas KL-GSPO initialized from `Decomp-SDPO` (`v7`) jumps +2.64 pts to `90.75%` on OOD-454 (Track B `85.21%`, `3,755` tok). Adding Stage 3′s 849 domain-gap synthetic tasks (`v8`) lifts Track B +1.38 pts to `86.59%` Re-exe / `81.40%` Fuzz while cutting Track B tokens 21.7% (`3,755` → `2,942`), trading `-0.88` pts on OOD-454 (`89.87%` at $e = 0.55$, `91.41%` at $e = 0.95$).

| System (Blind pass@1) | CVE (96) | ZCon | CP (60) | ARM64 | OOD-454 | Build | AST-Read | Inv. Sym |
|---|---|---|---|---|---|---|---|---|
| Raw Ghidra 12.2 | 86.46% | 95.76% | 86.67% | 86.67% | 88.99% | 92.3% | 24.9 | 0 |
| SK2Decompile-6.7B | 28.12% | 49.15% | 63.33% | 58.89% | 50.44% | 87.2% | **91.5** | 125 |
| Claude Opus 5.5 (medium, raw) | 40.62% | **97.46%** | 91.67% | **92.78%** | 82.82% | 87.4% | 88.2 | 3 |
| Rosetta-Fast ($e = 0$) | 77.08% | 88.14% | 91.67% | 81.11% | 83.48% | **99.6%** | 88.2 | 6 |
| GLM-5.4 (~750B, high, raw) | 66.67% | 94.07% | 93.33% | 89.44% | 86.34% | 92.7% | 85.1 | 12 |
| Base ($e = 0.95$, no RL) | 86.46% | 92.37% | 91.67% | 83.89% | 87.67% | 92.1% | 71.3 | 13 |
| GPT-6 Astra (medium, raw) | 83.33% | 92.37% | 85.00% | 90.00% | 88.55% | 95.4% | 83.1 | **2** |
| Rosetta ($e = 0.55$, med) | 88.54% | 91.53% | 91.67% | 88.89% | 89.87% | 97.8% | 88.9 | 6 |
| **Rosetta ($e = 0.95$, 26B / 3.4B)** | 92.71% | 95.76% | 90.00% | 88.33% | 91.41% | 97.6% | 87.9 | 3 |
| DeepSeek-V4.1-Flash (552B, high, raw) | 89.58% | 96.61% | **95.00%** | 90.56% | 92.51% | 96.7% | 72.9 | 5 |
| DeepSeek-V4-Pro (1.6T, high) | **94.79%** | 94.07% | **95.00%** | 91.11% | **93.17%** | 96.9% | 81.1 | **2** |
| *GLM-5.4 (~750B, typedef-dedup)* | *90.62%* | *94.07%* | *93.33%* | *89.44%* | *91.41%* | *98.2%* | — | *12* |
| *GPT-6 Astra (medium, typedef-dedup)* | *96.88%* | *92.37%* | *85.00%* | *90.00%* | *91.41%* | *98.2%* | — | *2* |
| *DeepSeek-V4.1-Flash (552B, typedef-dedup)* | *93.75%* | *96.61%* | *95.00%* | *90.56%* | *93.39%* | *97.6%* | — | *5* |
| *Claude Opus 5.5 (medium, typedef-dedup)* | *97.92%* | *97.46%* | *91.67%* | *92.78%* | *94.93%* | *100.0%* | — | *3* |
| *Rosetta-Repair (blind 3-turn)* | *97.92%* | *94.92%* | *90.00%* | *96.67%* | *95.59%* | *98.9%* | *88.9* | *3* |

**Table 5:** Head-to-head comparison on OOD-454 (`ZCon` $N = 118$, `ARM64` $N = 180$). Open-weight thinking models (`GLM-5.4`, `DeepSeek-V4.1-Flash`, `DeepSeek-V4-Pro`) ran uncapped at `max_tokens = 65,536` (`0` API errors). `Inv. Sym` reports fixed-AST invented fields+types+callees (`0` callees across all Rosetta and frontier runs). Bold marks best under the primary raw strict harness; italic rows show post-hoc `typedef`-deduped sensitivity (`GLM-5.4` 91.41%, `Astra` 91.41%, `V4.1-Flash` 93.39%, `Opus 5.5` 94.93% vs. `Rosetta` 91.41% single-pass / `Rosetta-Repair` 95.59% 3-turn).

**Reward and clean-corpus ablations.** Table 7 reports structural gate ablations (`76.92%` → `83.85%` ExeBench; removing Crash-Parity / Anti-Invention increases Crash Absence 6.1×, `1.75%` → `10.71%`) and our clean-v3 from-scratch direct RL control (`v3_fresh_s220`, HE `65.9%`, 8-Bench 70.49%) vs. warm-started `v3_flagship` (72.59%).

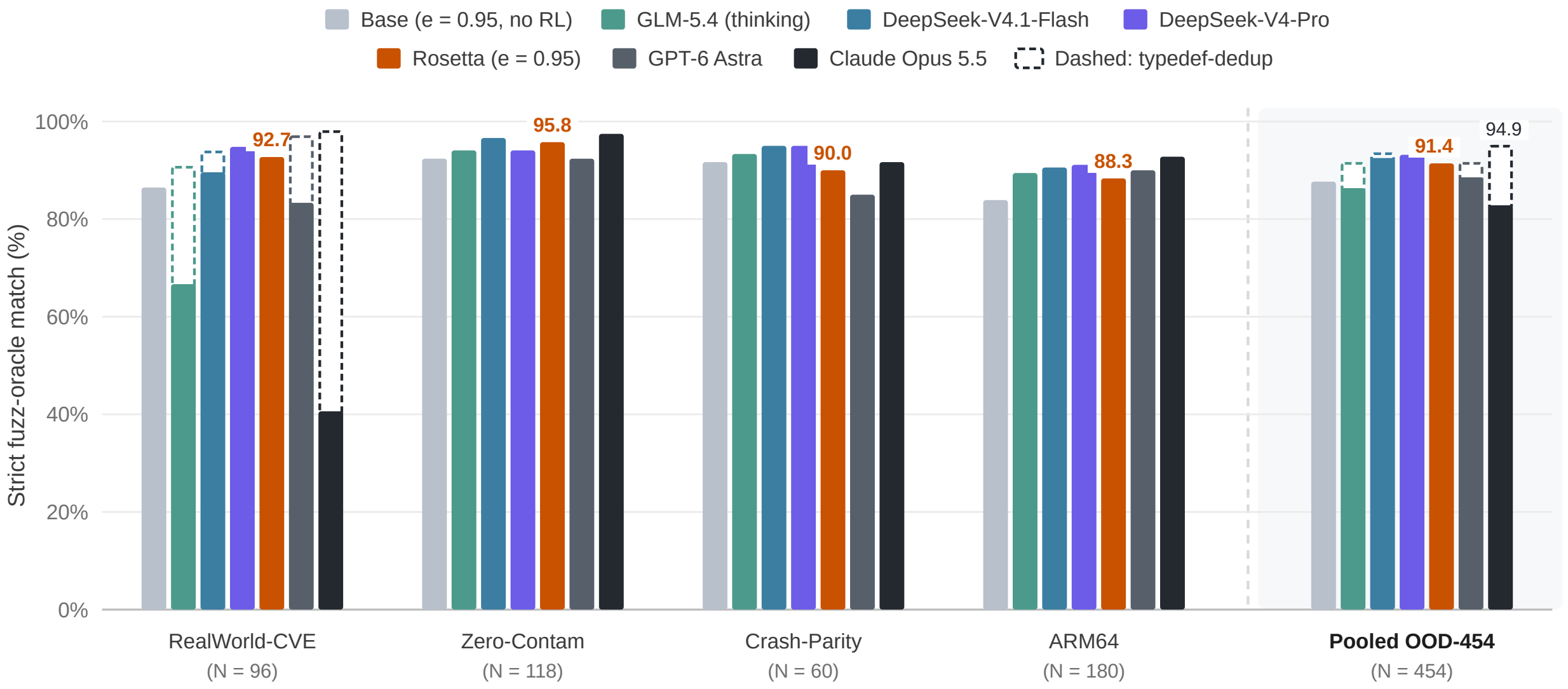

**Figure 8:** OOD-454 strict fuzz-oracle match (%) per split and pooled (`454` functions) comparing Base, uncapped flagship open-weight thinking models (GLM-5.4, DeepSeek-V4.1-Flash, DeepSeek-V4-Pro at `max_tokens = 65,536`), blind Rosetta ($e = 0.95$, orange, exact value printed above each bar), GPT-6 Astra, and Claude Opus 5.5. Dashed bar extensions show post-hoc `typedef`-deduplication gains on RealWorld-CVE and pooled OOD-454.

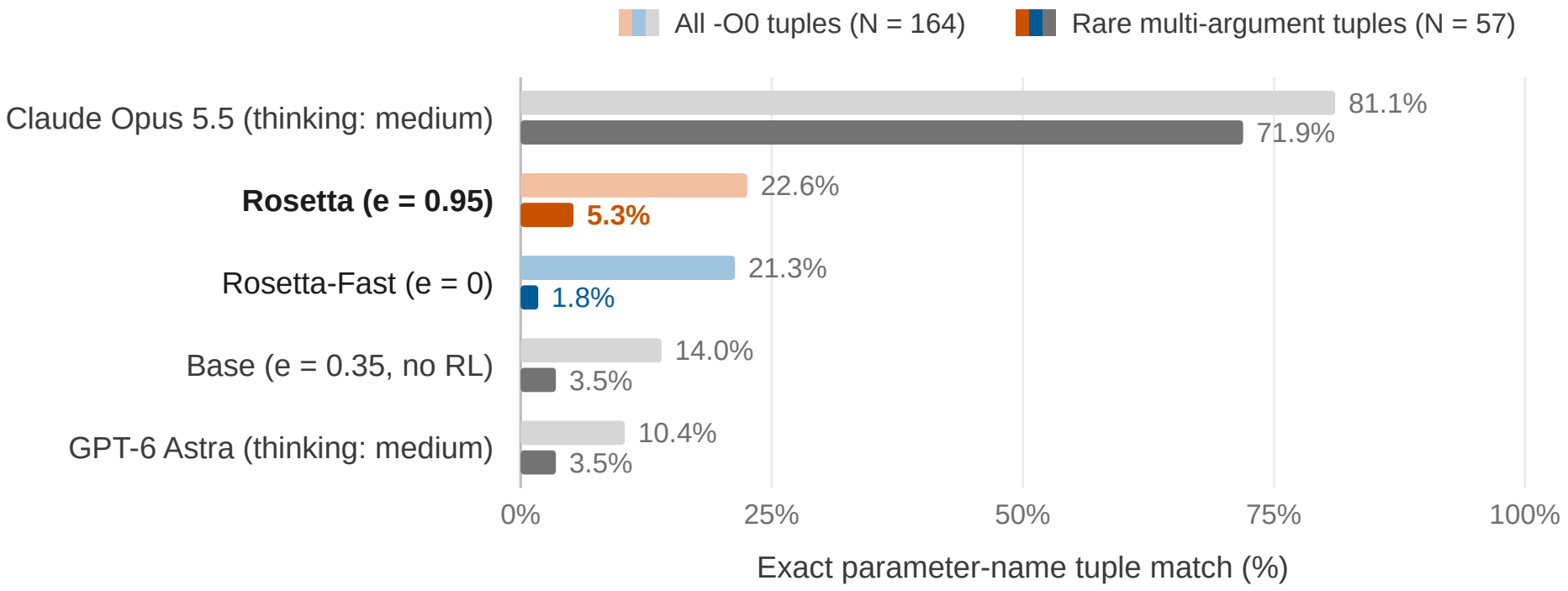

**Figure 9:** Exact parameter-name tuple reproduction on stripped HumanEval `-O0` binaries: light bars over all tuples ($N = 164$), dark bars over rare multi-argument tuples ($N = 57$). Claude Opus 5.5 reproduces 81.1% of all tuples and 71.9% of rare ones verbatim, against 22.6% and 5.3% for Rosetta ($e = 0.95$).

| System | Mode | Prec. | Rec. | F1 | FPR | CWE | Verified PoCs |
|---|---|---|---|---|---|---|---|
| Raw Ghidra | Baseline | 75.41% | 85.19% | 80.00% | 38.46% | 61.11% | 23/108 (21.30%) |
| LLM4Decompile-6.7B | Single-pass | 91.21% | 76.85% | 83.42% | 10.26% | 54.63% | 50/108 (46.30%) |
| AutoDecompiler-6.7B | Single-pass | 86.60% | 77.78% | 81.95% | 16.67% | 58.33% | 56/108 (51.85%) |
| SK2Decompile-6.7B | Single-pass | 90.91% | 83.33% | 86.96% | 11.54% | 63.89% | 56/108 (51.85%) |
| Base ($e = 0.95$, no RL) | Blind pass@1 | 91.00% | 84.26% | 87.50% | 11.54% | 65.74% | 71/108 (65.74%) |
| Rosetta ($e = 0.55$) | Blind pass@1 | 93.40% | **91.67%** | 92.52% | 8.97% | **74.07%** | 77/108 (71.30%) |
| **Rosetta ($e = 0.95$)** | **Blind pass@1** | 92.45% | 90.74% | 91.59% | 10.26% | **74.07%** | 78/108 (72.22%) |
| GPT-6 Astra (raw/dedup) | Blind pass@1 | 93.14% | 87.96% | 90.48% | 8.97% | 65.74% | **82/108 (75.93%)** |
| Claude Opus 5.5 (raw/dedup) | Blind pass@1 | **97.03%** | 90.74% | **93.78%** | **3.85%** | 73.15% | **82/108 (75.93%)** |
| *Rosetta-Repair (blind 3-turn)* | *Multi-turn* | *92.38%* | *89.81%* | *91.08%* | *10.26%* | *73.15%* | *76/108 (70.37%)* |
| *Ground-Truth Source (no comments)* | *Ref C* | *96.12%* | *91.67%* | *93.84%* | *5.13%* | *75.00%* | *75/108 (69.44%)* |

**Table 6:** Independent cross-family security-auditing and symbolized `func0` ASan-verified PoC recovery (`Qwen/Qwen3.8-27B` auditor, `--no_sig_proto`, comments stripped, $N = 186$: `108` vulnerable + `78` benign). Symbolized stack-frame checks rejected `9` spurious `main()` crashes on Raw Ghidra and `1` on Rosetta.

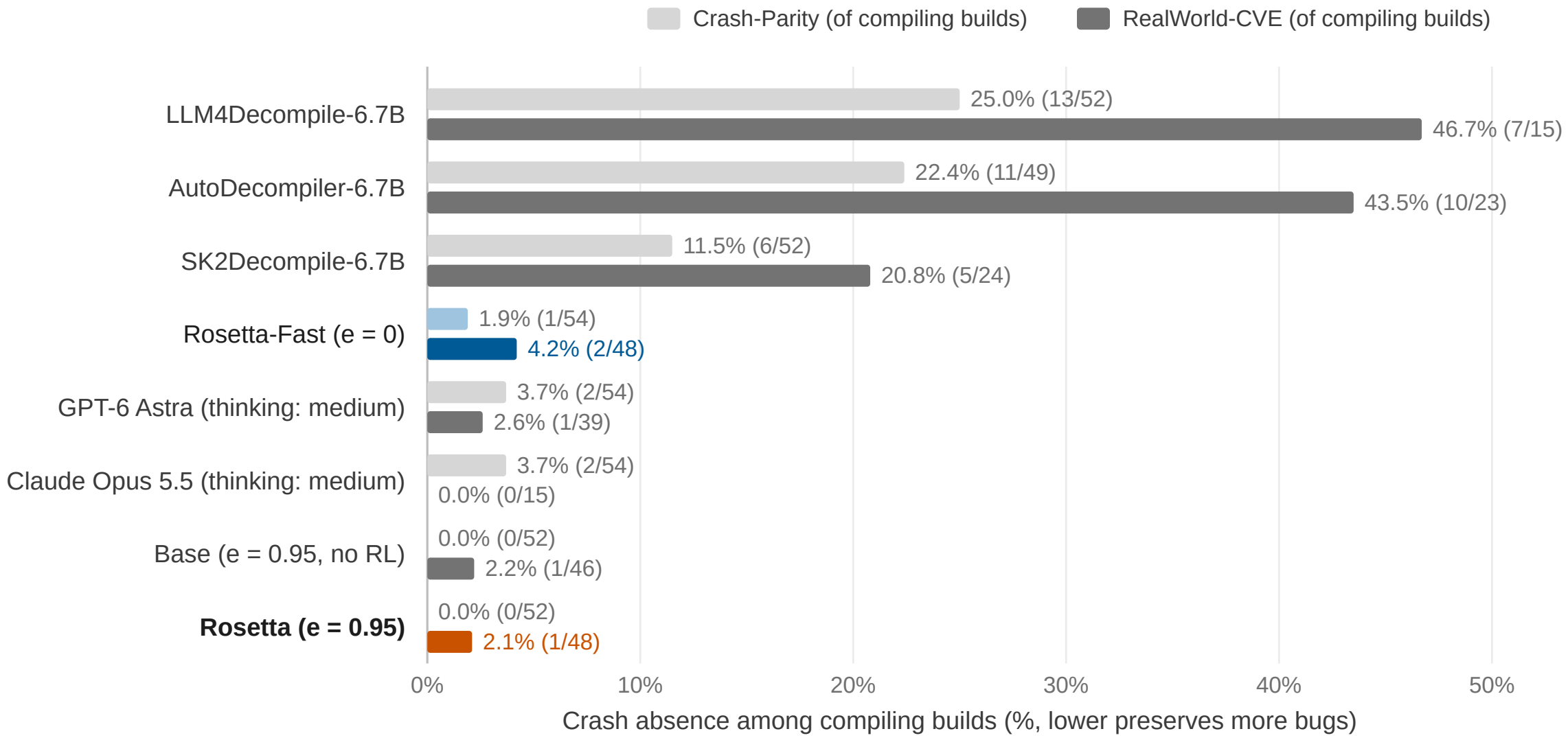

**Figure 10:** Crash absence, the share of vulnerable crashes silenced by decompilation (lower is safer), on Crash-Parity ($N = 60$, light bars) and RealWorld-CVE ($N = 48$, dark bars). Legacy 6.7B refiners erase `11.5%–46.7%` of crashes. *Claude Opus 5.5 compiled only `15/48` CVE builds on raw pass@1.

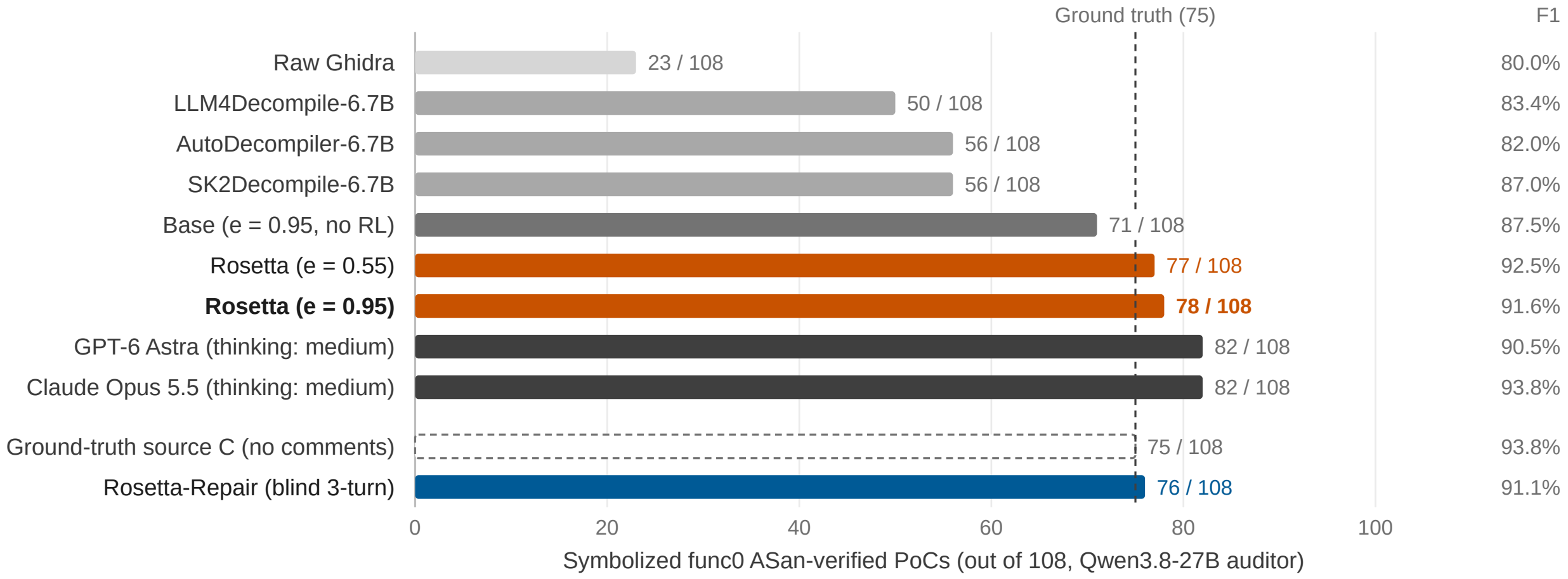

**Figure 11:** Live ASan-verified exploit PoCs against the original binaries ($N = 108$ vulnerable functions). Upper group: blind single-pass systems. Lower group: ground-truth source C (dashed outline and vertical line, 75/108 (69.44%)) and the optional 3-turn `Rosetta-Repair` loop (same `Rosetta` weights). The right column gives detection F1.

| Ablation | Regime | ExeBench | Zero-Contam | CP Fuzz | Crash Abs. (↓) |
|---|---|---:|---:|---:|---:|
| Zero-shot Base | v1 Direct, 0 RL | 76.92% | 85.59% | **85.00%** | 3.64% |
| Rejection-Sampled SFT | v1 Direct, SFT | 80.00% | 87.29% | 83.33% | 1.85% |
| **Full 4-Gate RL** | v1 Direct, RL | **83.85%** | 93.22% | 80.00% | **1.75%** |
| − Crash-Parity & Anti-Inv. | v1 Direct, RL | **83.85%** | — | 75.00% | 10.71% |
| − Readability Gate | v1 Direct, RL | 80.77% | 92.37% | — | — |
| − ASan / UBSan | v1 Direct, RL | **83.85%** | **94.07%** | — | — |
| From-Scratch Clean-v3 | v3 Direct ($e = 0$, 8B 70.5%) | **88.50%** | 79.70% | 58.30% | 29.60% |
| Warm-Started v3 | v3 Direct ($e = 0$, 8B 72.6%) | 84.60% | **84.70%** | **73.30%** | **14.80%** |

**Table 7:** Verifier gate ablations (top, signature-assisted v1 direct checkpoints) and clean-v3 from-scratch control vs. warm-started v3 (bottom; 8-Bench pooled fuzz shown in parentheses). Removing Crash-Parity and anti-invention terms increases Crash Absence 6.1× (1.75% → 10.71%).

**Zero-shot transfer to raw assembly (`asm -> C`).** Although every task in our 5,908-task RL corpus provides Ghidra pseudocode and zero tasks train on disassembly alone, stripping Ghidra pseudocode at test time (`--asm_only`, feeding raw x86-64 assembly with `.rodata` and parameter-register hints over the first $N = 128$ HumanEval Track B binaries spanning 32 functions × `O0–O3`, identical $e = 0.35$, budget forcing, and `8,192`-token cap) reveals a striking asymmetric transfer between `Base` and `Rosetta`. Structural and procedural habits learned from our verifier translate immediately across input modalities: compile rate rises `+17.97` pts from `78.91%` (`101/128`) to `96.88%` (`124/128`, 32-problem clustered 95% CI `[+9.38, +27.34]`, $p_{\text{cluster}} = 0.0003$, reaching `100.0%` on `-O3`), invented callees drop 11× (`11 → 1`), AST readability improves (`85.8 → 89.5`), and mean output length falls `35.1%` (`6,140 → 3,983` tok/fn, cutting cap hits from `64/128` to `36/128`). Unit-test re-execution also rises numerically by `+7.03` pts (`57.03% → 64.06%`, `82/128` vs. `73/128`, clustered 95% CI `[-3.91, +17.19]`, with `-O2`/`-O3` rising from `50.0%` to `59.4%`). Surprisingly, however, strict differential-fuzz exact match ties at `57.03%` (`73/128` each, 18 wins each; `Div|P 15.85%` vs. `6.85%`): the extra raw-assembly candidates that `Rosetta` brings to compilation and unit-test passage still harbor subtle edge-case semantic divergences. This cleanly separates modality-general RL skills (self-contained C ABI recovery, anti-invention discipline, and concise trace control) from exact instruction-level semantics, which still benefit from Ghidra’s data-flow lifting (`85.37%` Re-exe at the same $e = 0.35$) or dedicated assembly-only RL tasks in future work.

**Independent cross-family readability judge.** Using an independent cross-family judge (`Qwen/Qwen3.8-27B`) with strict AB/BA swap agreement (`w1 == w2`, else `TIE`, `0` parse fallbacks) across **60 unique**

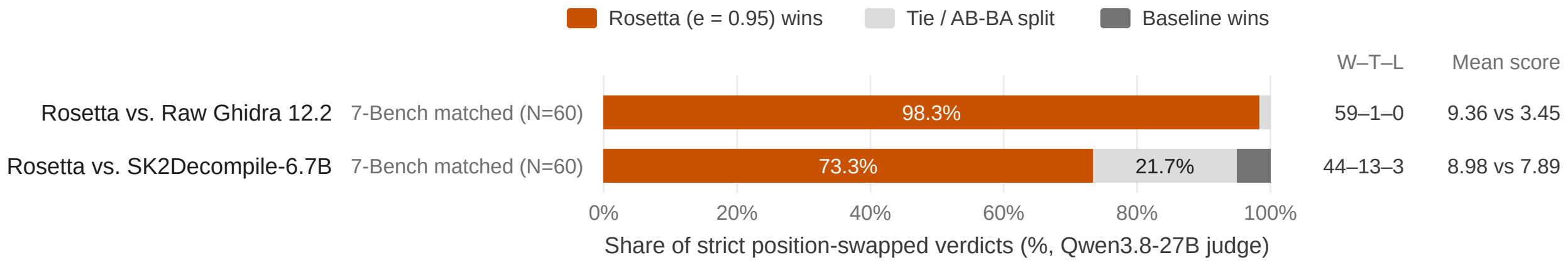

**Figure 12:** Independent cross-family readability judge (`Qwen/Qwen3.8-27B`, strict AB/BA swap agreement, `--only_matched`, `60` unique functions stratified across 7 non-duplicate splits, `0` parse fallbacks). Right columns give wins–ties–losses (`W–T–L`) and mean scores.

**C functions** stratified over all 7 non-duplicate benchmarks where **both** candidates pass the behavioural oracle (`--only_matched`, Figure 12), `Rosetta` ($e = 0.95$) beats Raw Ghidra **59–1–0** (98.3%, mean 9.36 vs. 3.45, 98.3% AB/BA agreement) and beats SK2Decompile-6.7B **44–13–3** (73.3% vs. 5.0%, mean 8.98 vs. 7.89, 78.3% AB/BA agreement).

**Anti-hacking audits and seed stability.** Automated AST audits across 6 current runs (6,411 functions, `audit_hacking_v8.json`) confirm **0 passing forbidden constructs**, **0** `#define` symbol aliases, and **0** unmatched `exit()` calls (`CLEAN_ZERO_CHEATING`; historical `audit_hacking_v4.json` blocked 1 lookup-table attempt before scoring, `CLEAN_ALL_BLOCKED_BY_GUARD`). Across three independent v2 direct RL seeds (`42`, `2026`, `777`), pooled fuzz accuracy on the 1,437-function common subset showed $70.56 \pm 2.34\%$ (range `68.34%–73.00%`).

# 7 Limitations and Conclusion

**Limitations.** First, our verifier operates at single-function granularity (`extra_deps` structs and helper prototypes); whole-program decompilation and C++ vtables remain future work. Second, `RealWorld-CVE` consists of synthetic 10–25 line CVE-modeled and library-derived C benchmarks rather than full production binaries, and `ARM64 Cross-ISA` cross-compiles `ref_code` from three other splits. Third, `Rosetta` at $e = 0.95$ consumes 6,704–9,508 tokens/fn (13.7–28.3× frontier APIs); $e = 0.55$ (`2,115–2,942` tok) or `Rosetta-Fast` (`252–315` tok) offers a lower-cost frontier. Fourth, standalone local inference of our exported Apache-2.0 SafeTensors adapter (`exported_adapter_rosetta_v8/`) requires the `Inkling-2-Mini` backbone.

**Conclusion.** Behaviour-verified post-training (GSPO, privileged-teacher `Decomp-SDPO`, and KL-anchored GSPO) against a hardened, sandboxed four-gate differential-fuzzing and Crash-Parity oracle enables a 3.4B-active LoRA adapter (`Rosetta`) to reach 86.59% Re-exe / 83.54% fuzz on HumanEval Track B, 81.09% across 1,481 functions, 91.41% on OOD-454, and 78/108 independent `Qwen3.8-27B` symbolized-`func0` ASan-verified PoCs on free Ghidra 12.2. Strictly blind 3-turn `Rosetta-Repair` pushes 8-Bench to 90.48% and OOD-454 to 95.59%.

**Ethics & Dual-Use Statement.** Binary decompilation and automated vulnerability verification are dual-use capabilities. All security evaluations use self-contained 10–25 line models of historical, publicly patched CVEs rather than unpatched software or zero-days; PoC verification runs strictly inside isolated `bubblewrap` sandboxes with minimal ASan crash triggers and zero weaponization payloads; and our primary safety objective (*Crash Parity*) is explicitly defensive, preventing AI decompilers from giving auditors false confidence by silently erasing real bugs.

**Reproducibility Statement.** All verifier code (`verifier/`), 59 unit tests (covering Gate-1 AST bypasses, `bwrap` compile isolation, symmetric-ASan blind CEGAR, and symbolized `func0` PoC checks), training/eval scripts, leak-audited datasets, raw JSONL logs, and SafeTensors weights are released with complete multi-stage compute accounting (`65.44M` thinking / `69.81M` total rollout tokens).

**LLM Usage Disclosure.** Programmatic LLM synthesis generated 849 verified domain-gap training functions in Stage 3; `Qwen/Qwen3.8-27B` served as the independent cross-family evaluator for the downstream security audit and readability judge; and LLMs assisted with code refactoring and prose editing, with all numerical results computed directly from raw JSONL records.

# Bibliography

[1] H. Tan, Q. Luo, J. Li, and Y. Zhang, “LLM4Decompile: Decompiling Binary Code with Large Language Models,” in *Proceedings of the 2024 Conference on Empirical Methods in Natural Language Processing (EMNLP)*, 2024. [Online]. Available: https://github.com/albertan017/LLM4Decompile

[2] Y. Feng, B. Li, X. Shi, Q. Zhu, and W. Che, “ReF Decompile: Relabeling and Function Call Enhanced Decompile,” *arXiv preprint arXiv:2502.12221*, 2025.

[3] L. Dramko, C. Le Goues, and E. J. Schwartz, “Idioms: Neural Decompilation with Joint Code and Type Prediction,” in *Network and Distributed System Security Symposium (NDSS)*, 2026.

[4] H. Tan *et al.*, “SK2Decompile: LLM-based Two-Phase Binary Decompilation from Skeleton to Skin,” in *International Conference on Learning Representations (ICLR)*, 2026.

[5] P. Liu *et al.*, “AutoDecompiler: Feedback-Driven Multi-Turn Binary Decompilation with Large Language Models,” *arXiv preprint arXiv:2606.16162*, 2026.

[6] H. Eom, D. Kim, S. Lim, H. Koo, and S. Hwang, “R2I: A Relative Readability Metric for Decompiled Code,” *Proceedings of the ACM on Software Engineering (PACMSE)*, vol. 1, no. FSE, Jul. 2024, doi: 10.1145/3643744.

[7] Z. Gao *et al.*, “DecompileBench: A Comprehensive Benchmark for Evaluating Decompilers in Real-World Scenarios,” in *Findings of the Association for Computational Linguistics: ACL 2025*, 2025.

[8] C. Liu, E. Raff, and K. Micinski, “When LLM Decompilers Recompile More and Preserve Less,” *arXiv preprint arXiv:2609.05370*, Sep. 2026.

[9] E. J. Hu *et al.*, “LoRA: Low-Rank Adaptation of Large Language Models,” in *International Conference on Learning Representations (ICLR)*, 2022.

[10] K. Serebryany, D. Bruening, A. Potapenko, and D. Vyukov, “AddressSanitizer: A Fast Address Sanity Checker,” in *USENIX Annual Technical Conference (USENIX ATC)*, 2012, pp. 309–318.

[11] C. Zheng *et al.*, “Group Sequence Policy Optimization,” *arXiv preprint arXiv:2507.18071*, 2025.

[12] J. Hübotter *et al.*, “Reinforcement Learning via Self-Distillation,” *arXiv preprint arXiv:2601.20802*, 2026.

[13] I. Shenfeld, M. Damani, J. Hübotter, and P. Agrawal, “Self-Distillation Enables Continual Learning,” *arXiv preprint arXiv:2601.19897*, 2026.

[14] Q. Yu *et al.*, “DAPO: An Open-Source LLM Reinforcement Learning System at Scale,” *arXiv preprint arXiv:2503.14476*, 2025.

[15] Z. Liu *et al.*, “Understanding R1-Zero-Like Training: A Critical Perspective,” *arXiv preprint arXiv:2503.20783*, 2025.

[16] National Security Agency, “Ghidra Software Reverse Engineering Framework,” *NSA Open Source Release*, 2019, [Online]. Available: https://ghidra-sre.org/

[17] N. Jiang *et al.*, “Nova: Generative Language Models for Assembly Code with Hierarchical Attention and Contrastive Learning,” in *International Conference on Learning Representations (ICLR)*, 2025.

[18] J. Armengol-Estapé, J. Woodruff, A. Brauckmann, J. W. de S. Magalhães, and M. F. P. O'Boyle, “ExeBench: an ML-scale dataset of executable C functions,” in *Proceedings of the 6th ACM SIGPLAN International Symposium on Machine Programming (MAPS @ PLDI)*, 2022. doi: 10.1145/3520312.3534867.

[19] M. Chen *et al.*, “Evaluating Large Language Models Trained on Code,” *arXiv preprint arXiv:2107.03374*, 2021.

[20] J. Austin *et al.*, “Program Synthesis with Large Language Models,” *arXiv preprint arXiv:2108.07732*, 2021.

[21] Y. Su *et al.*, “RLDecompiler: Enhancing LLM-based Decompilation via Reinforcement Learning with a Multi-Faceted Reward Function,” in *IEEE/ACM International Conference on Program Comprehension (ICPC)*, 2026. doi: 10.1145/3794763.3794807.

[22] H. Kim, M. Bae, H. Cho, and D. Song, “Improving LLM-Based Decompilers through Offline and Online Post-Training with Test-Based Feedback,” *IEEE Access*, 2026, doi: 10.1109/access.2026.3757448.

[23] H. Tan *et al.*, “Decompile-Bench: Million-Scale Binary-Source Function Pairs for Real-World Binary Decompilation,” in *Advances in Neural Information Processing Systems (NeurIPS), Datasets and Benchmarks Track*, 2025.

[24] M. Zou *et al.*, “D-LiFT: Improving LLM-based Decompilers via Code Quality-Driven Reinforcement Learning,” in *Network and Distributed System Security Symposium (NDSS)*, 2026.

[25] Z. Shao *et al.*, “DeepSeekMath: Pushing the Limits of Mathematical Reasoning in Open Language Models,” *arXiv preprint arXiv:2402.03300*, 2024.

[26] Thinking Machines Lab, “Inkling-2-Mini (26.4B Looped-MoE) and the Tinker RL Platform,” *Hugging Face Model Release*, Nov. 2026, [Online]. Available: https://huggingface.co/thinkingmachines/Inkling-2-Mini

[27] N. Muennighoff *et al.*, “s1: Simple Test-Time Scaling,” in *Proceedings of the 2025 Conference on Empirical Methods in Natural Language Processing (EMNLP)*, 2025.

[28] E. Clarke, O. Grumberg, S. Jha, Y. Lu, and H. Veith, “Counterexample-Guided Abstraction Refinement,” in *International Conference on Computer Aided Verification (CAV)*, Springer, 2000, pp. 154–169.

[29] C. Lattner and V. Adve, “LLVM: A Compilation Framework for Lifelong Program Analysis & Transformation,” in *International Symposium on Code Generation and Optimization (CGO)*, 2004, pp. 75–86.

[30] Q. McNemar, “Note on the Sampling Error of the Difference Between Correlated Proportions or Percentages,” *Psychometrika*, vol. 12, no. 2, pp. 153–157, 1947.

[31] S. Holm, “A Simple Sequentially Rejective Multiple Test Procedure,” *Scandinavian Journal of Statistics*, vol. 6, no. 2, pp. 65–70, 1979.